\documentclass[11pt]{article}
\usepackage[preprint]{acl}
\usepackage{times}
\usepackage{latexsym}
\usepackage[T1]{fontenc}
\usepackage[utf8]{inputenc}
\usepackage{microtype}
\usepackage{inconsolata}
\usepackage{amsmath,amssymb}
\DeclareMathAlphabet{\mathsd}{OT1}{ptm}{m}{n}
\usepackage{pifont}
\usepackage{booktabs,graphicx,float,needspace}
\usepackage{xfp}
\usepackage{colortbl}
\usepackage{longtable,array,calc}
\usepackage{multirow}

\usepackage{fvextra}
\usepackage{etoolbox}
\usepackage{url}

\newsavebox{\TableBox}
\newcommand{\scaledtable}[3][\maxdimen]{%
  \sbox{\TableBox}{\ignorespaces#3\unskip}%
  \scalebox{\fpeval{#2 * min(1, \number\linewidth / \number\wd\TableBox,
      \number\dimexpr#1\relax / (\number\ht\TableBox + \number\dp\TableBox))}}{\usebox{\TableBox}}%
}
\definecolor{BenchYes}{RGB}{35,125,70}
\definecolor{BenchNo}{RGB}{190,49,49}
\definecolor{BenchPartial}{RGB}{174,118,20}
\definecolor{GroupTint}{RGB}{240,241,243}
\definecolor{PromptInk}{HTML}{253647}
\definecolor{PromptBorder}{HTML}{CCD5DE}
\definecolor{PromptBackground}{HTML}{FAFBFC}
\newsavebox{\PromptBox}
\newenvironment{promptpanel}[1]{%
  \par\addvspace{7pt}\begingroup
  \setlength{\fboxsep}{6pt}\setlength{\fboxrule}{0.4pt}%
  \begin{lrbox}{\PromptBox}%
  \begin{minipage}{\dimexpr\linewidth-2\fboxsep-2\fboxrule\relax}%
  \fontsize{9.5pt}{10.25pt}\selectfont
  \setlength{\parindent}{0pt}\setlength{\parskip}{2pt}%
  \color{PromptInk}%
  {\fontsize{10.5pt}{12pt}\selectfont\bfseries #1\par}%
  \vspace{1pt}{\color{PromptBorder}\hrule}\vspace{4pt}%
}{%
  \end{minipage}\end{lrbox}%
  \Needspace{\dimexpr\ht\PromptBox+\dp\PromptBox+2\fboxsep+2\fboxrule\relax}%
  \noindent\fcolorbox{PromptBorder}{PromptBackground}{\usebox{\PromptBox}}\par
  \endgroup
}
\newcommand{\promptheading}[1]{%
  \par\addvspace{3pt}\noindent{\bfseries #1}\par\nobreak\vspace{-1pt}\nobreak
}
\newcommand{\promptcode}[1]{{\ttfamily #1}}
\newenvironment{promptlist}{%
  \begin{list}{\textbullet}{%
    \setlength{\leftmargin}{11pt}\setlength{\labelwidth}{5pt}%
    \setlength{\labelsep}{6pt}\setlength{\topsep}{1pt}%
    \setlength{\itemsep}{1pt}\setlength{\parsep}{0pt}%
    \setlength{\partopsep}{0pt}%
  }%
}{\end{list}}
\title{SortinoStreet: Evaluating Persistent LLM Traders Against the Tape}
\author{\normalfont
Quanfeng Lu\textsuperscript{1}\textsuperscript{\ensuremath{\dagger}}\quad Yike Wang\textsuperscript{1}\quad Shuai Zhong\textsuperscript{1}\\[3pt]
Jiayan Guo\textsuperscript{2}\quad Sijun He\textsuperscript{2}\quad Ye Luo\textsuperscript{1}\quad Ping Luo\textsuperscript{1}\\[7pt]
{\normalsize\textsuperscript{1}The University of Hong Kong\qquad\textsuperscript{2}Yuanbao Team, Tencent} \\[0.3em]
{\small\url{https://github.com/Lqf-HFNJU/SortinoStreet}}
}
\begin{document}
\maketitle
\raggedbottom
\begingroup
\let\thefootnote\relax
\footnotetext{\ensuremath{\dagger}Work done during an internship at Tencent Yuanbao.}
\endgroup
\setcounter{footnote}{0}
\begin{abstract}
LLM agents increasingly act across multiple days, and financial trading makes this temporal dependence concrete: market research becomes executable orders whose consequences persist in account positions and memory. However, existing benchmarks rely on simplified market assumptions, and potential prior knowledge of market outcomes limits what their results reveal, leaving open whether agents can sustain trading under realistic constraints. To address this gap, we introduce SortinoStreet, a unified environment for stock, ETF, and option trading in broker-connected paper-trading and local backtest modes, alongside DayWeave, a reference harness that organizes daily trading routines through agent-maintained memory and skills while preserving model autonomy over research, memory, and execution. To rule out potential prior knowledge of market outcomes, we evaluate leading proprietary and open-weight models strictly on post-release market periods. Across paper-trading and backtest modes, our comprehensive evaluations show that some LLM agents can trade profitably, yet achieving sustained profitability remains challenging. Behavioral analysis across exposure, run-to-run consistency, and decision intervals offers insights into designing autonomous trading agents.
\end{abstract}

\section{Introduction}\label{introduction}

LLM agents increasingly carry out complex tasks through multi-turn
interaction with tools and external state \citep{react2023,
sweagent2024, webarena2024}. As these tasks extend across multiple days,
earlier actions alter both the information available and the actions
that remain feasible \citep{meng2026clawmark}, so plans and memory must
be carried forward and revised as the task evolves. Financial trading
makes this state dependency concrete: market analysis must translate
into an instrument choice, a position size, and an executable order.
Positions commit capital, resting orders can fill between decision
windows, and later decisions must adapt to realized executions and
evolving market state.

Evaluating this process requires linking outcomes to the underlying decisions that generate them. While a return merely summarizes a realized portfolio path, metrics such as capital commitment, trading activity, research effort, and adaptation to execution feedback reveal how an agent actually pursues it. Although a growing body of benchmarks evaluates agents on market tasks \citep{investorbench2025, stockbench2025, aitrader2025, ktdfin2026, livetradebench2025, deepfund2025, liveoption2026}, simplified trading assumptions and potential prior knowledge of market outcomes limit what their results reveal about sustained trading capability (Table~\ref{tab:benchmark_comparison}). Consequently, existing evaluations leave open whether LLM agents can operate as capable investors under realistic market conditions.

\begin{table*}[t]
\centering
\scaledtable{1.0}{\begingroup%
\definecolor{SortinoTint}{RGB}{236,243,250}%
\definecolor{BenchYes}{RGB}{35,125,70}%
\definecolor{BenchNo}{RGB}{190,49,49}%
\definecolor{BenchPartial}{RGB}{174,118,20}%
\newcommand{\BenchCell}[1]{\raisebox{\dimexpr-.5\height+.5ex\relax}{\shortstack[c]{#1}}}%
\begin{tabular}{@{}l| ccccccccc@{}}%
\toprule
Benchmark & Securities & Fees & \BenchCell{Data\\access} & \BenchCell{Equity\\margin} & \BenchCell{Equity\\shorting} & \BenchCell{Trading\\actions} & Live & Backtest & \BenchCell{Leakage\\control} \\
\midrule
InvestorBench & Stocks/ETFs/crypto & \textcolor{BenchNo}{\ding{55}} & Provided & \textcolor{BenchNo}{\ding{55}} & \textcolor{BenchYes}{\ding{51}} & Signals & \textcolor{BenchNo}{\ding{55}} & \textcolor{BenchYes}{\ding{51}} & \textcolor{BenchNo}{\ding{55}} \\
StockBench & Stocks & \textcolor{BenchYes}{\ding{51}} & Provided & \textcolor{BenchNo}{\ding{55}} & \textcolor{BenchNo}{\ding{55}} & Allocations & \textcolor{BenchNo}{\ding{55}} & \textcolor{BenchYes}{\ding{51}} & \textcolor{BenchPartial}{\ensuremath{\triangle}} \\
AI-Trader & Stocks/crypto/event contracts & \textcolor{BenchYes}{\ding{51}} & Tools & \textcolor{BenchNo}{\ding{55}} & \textcolor{BenchYes}{\ding{51}} & Orders & Sim. & \textcolor{BenchYes}{\ding{51}} & \textcolor{BenchYes}{\ding{51}} \\
KTD-Fin & Stocks & \textcolor{BenchYes}{\ding{51}} & Tools & \textcolor{BenchNo}{\ding{55}} & \textcolor{BenchNo}{\ding{55}} & Orders / Allocations & \textcolor{BenchNo}{\ding{55}} & \textcolor{BenchYes}{\ding{51}} & \textcolor{BenchPartial}{\ensuremath{\triangle}} \\
LiveTradeBench & Stocks/crypto/event contracts & \textcolor{BenchNo}{\ding{55}} & Provided & \textcolor{BenchNo}{\ding{55}} & \textcolor{BenchNo}{\ding{55}} & Allocations & Sim. & \textcolor{BenchYes}{\ding{51}} & \textcolor{BenchYes}{\ding{51}} \\
DeepFund & Stocks/ETFs & \textcolor{BenchNo}{\ding{55}} & Analysts & \textcolor{BenchNo}{\ding{55}} & \textcolor{BenchNo}{\ding{55}} & Orders & Sim. & \textcolor{BenchYes}{\ding{51}} & \textcolor{BenchYes}{\ding{51}} \\
LiveOption & Options & \textcolor{BenchYes}{\ding{51}} & Provided & \textcolor{BenchNo}{\ding{55}} & \textcolor{BenchNo}{\ding{55}} & Orders & \textcolor{BenchNo}{\ding{55}} & \textcolor{BenchYes}{\ding{51}} & \textcolor{BenchPartial}{\ensuremath{\triangle}} \\
\midrule
\rowcolor{SortinoTint}
\textbf{SortinoStreet} & Stocks/ETFs/options & \textcolor{BenchYes}{\ding{51}} & Tools & $4\times$ & \textcolor{BenchYes}{\ding{51}} & Orders & Broker & \textcolor{BenchYes}{\ding{51}} & \textcolor{BenchYes}{\ding{51}} \\
\bottomrule
\end{tabular}%
\endgroup%
}
\caption{Comparison of Trading Agent Evaluation Benchmarks. \emph{Fees} indicates support for transaction fees.
\emph{Provided} denotes observations supplied by the environment,
including information selectively retrieved within a predefined workflow.
Trading actions are categorized as \emph{Signals} (buy/sell/hold decisions
without sizing), \emph{Allocations} (target holdings), and \emph{Orders}
(individual trade requests).
\emph{Sim.} and \emph{Broker} denote local
simulation and broker-connected paper trading, respectively.
\textcolor{BenchPartial}{\ensuremath{\triangle}} denotes partial mitigation
of information leakage in historical replay.}

\label{tab:benchmark_comparison}
\end{table*}

We introduce \textbf{SortinoStreet}, a unified environment that pairs
agent-directed research with stock, exchange-traded fund (ETF), and option trading in two execution modes: \textbf{paper-trading mode} routes orders to broker paper accounts, and \textbf{backtest mode} simulates execution locally on historical market data. In both modes, the agent sees prices, news, company fundamentals, macroeconomic indicators, and option chains alongside persistent account state. Long and short positions, up to \(4\times\) equity buying power, margin and collateral, transaction fees, and working orders then connect each action to later decisions. To organize sustained participation, we also provide \textbf{DayWeave}, a
reference harness that mirrors human trading routines across pre-market planning, intraday trading, and post-market review. DayWeave carries plans and experience across fresh conversations through three tiers of agent-maintained memory and provides practical tools and on-demand skills. The harness structures the opportunities and context, leaving the model full autonomy over what to research, remember, and trade. 

Using SortinoStreet and DayWeave, we evaluate LLM agents across both
execution modes strictly on market periods following each model's
release to rule out potential prior knowledge of market outcomes. Our results show that current LLM
agents can trade profitably, yet achieving consistent returns remains
challenging. In \(15\)-session prospective paper trading, only four of the
eight frontier models finish in profit, led by Hy4 preview at \(2.71\%\),
which beats buy-and-hold SPY (\(1.39\%\)) but trails QQQ (\(6.57\%\)). In
the long-term backtests spanning six months, all nine earlier models
trail QQQ in net return, though Claude Opus 4.6 achieves a Sortino ratio
of \(3.36\) and a Sharpe ratio of \(1.72\), outperforming QQQ (\(2.55\)
and \(1.67\)). Behavioral analysis shows that capital commitment, rather
than trading activity, separates profitable paper accounts from
unprofitable ones and is closely linked to portfolio risk. Yet every
model keeps average gross exposure below \(40\%\), largely explaining why
agents lag passive indices in a rising market. Across repeated backtest
runs, each model's trading style remains stable even as its returns vary
widely. We further compare decision intervals from \(20\) minutes to one
day, finding that no single interval is optimal for every model, and that
finer windows add intraday round trips without increasing risk.

In summary, we make three key contributions. 1) We introduce SortinoStreet, a unified
environment for stock, ETF, and option trading in paper-trading and
backtest modes, together with DayWeave, a reference harness for daily
planning, trading, and review. 2) We restrict each model strictly to
post-release market periods to rule out potential prior knowledge of market outcomes, and conduct
extensive evaluations of leading proprietary and open-weight LLMs across
both paper-trading and backtest modes. 3) We provide a multi-dimensional
behavioral and stability analysis across repeated runs, trading activity,
capital commitment, and decision intervals, showing that current LLM
agents can trade profitably but not consistently.

\section{Related Work}\label{related-work}

\paragraph{Trading agent evaluation.}
Recent benchmarks evaluate LLM trading agents across asset classes,
decision interfaces, and execution settings
\citep{investorbench2025,stockbench2025,aitrader2025,ktdfin2026,
livetradebench2025,deepfund2025,liveoption2026}.
Table~\ref{tab:benchmark_comparison} compares these benchmarks with SortinoStreet.
Temporal leakage remains a key challenge: filtering observations by
decision time prevents access to future data, but models may have
already learned historical market outcomes during training, posing
a risk of future-information leakage in backtests
\citep{profitmirage2025,fincad2026}.
Execution realism also varies across benchmarks.
AI-Trader, DeepFund, and LiveTradeBench use live market data but
simulate execution locally, whereas broker-connected paper trading
exposes agents to realistic order handling, buying-power constraints,
rejections, and partial fills \citep{alpacapaper2026}.
SortinoStreet combines post-release evaluation, time-filtered information,
and broker-connected paper trading with a shared interface for
its paper-trading and backtest modes.
It supports recurring research and order management across stocks,
ETFs, and options, with persistent positions and execution feedback.

\paragraph{Stateful agents, workflows, and harnesses.}
Interactive benchmarks connect agent decisions to changing external
state across web, desktop, and mobile tasks
\citep{webarena2024,osworld2024}. Harnesses organize
observation and tool use \citep{sweagent2024,openhands2024}; memory,
reflection, and reusable skills support continuity across decisions
\citep{generativeagents2023,reflexion2023,voyager2024, guiodyssey2025}. Financial workflows
similarly use memory and analyst roles \citep{finmem2023,tradingagents2024}.
SortinoStreet naturally fits this tool-use paradigm: agents research
markets, inspect accounts, and manage orders through a common tool
interface, then use the resulting feedback to decide what to do next.
Persistent account state connects these interactions across time,
making the consequences of earlier actions part of later decisions.
DayWeave provides a reference harness for this setting, combining a daily
schedule, fresh conversations, agent-maintained memory, and on-demand
skills. It leaves research, memory, and trading decisions to the model,
supporting comparisons of how models carry plans forward and revise
actions after execution feedback.

\section{Environment and Reference Harness}\label{the-sortinostreet-environment}

\begin{figure*}[t]
\centering\includegraphics[width=.9\textwidth]{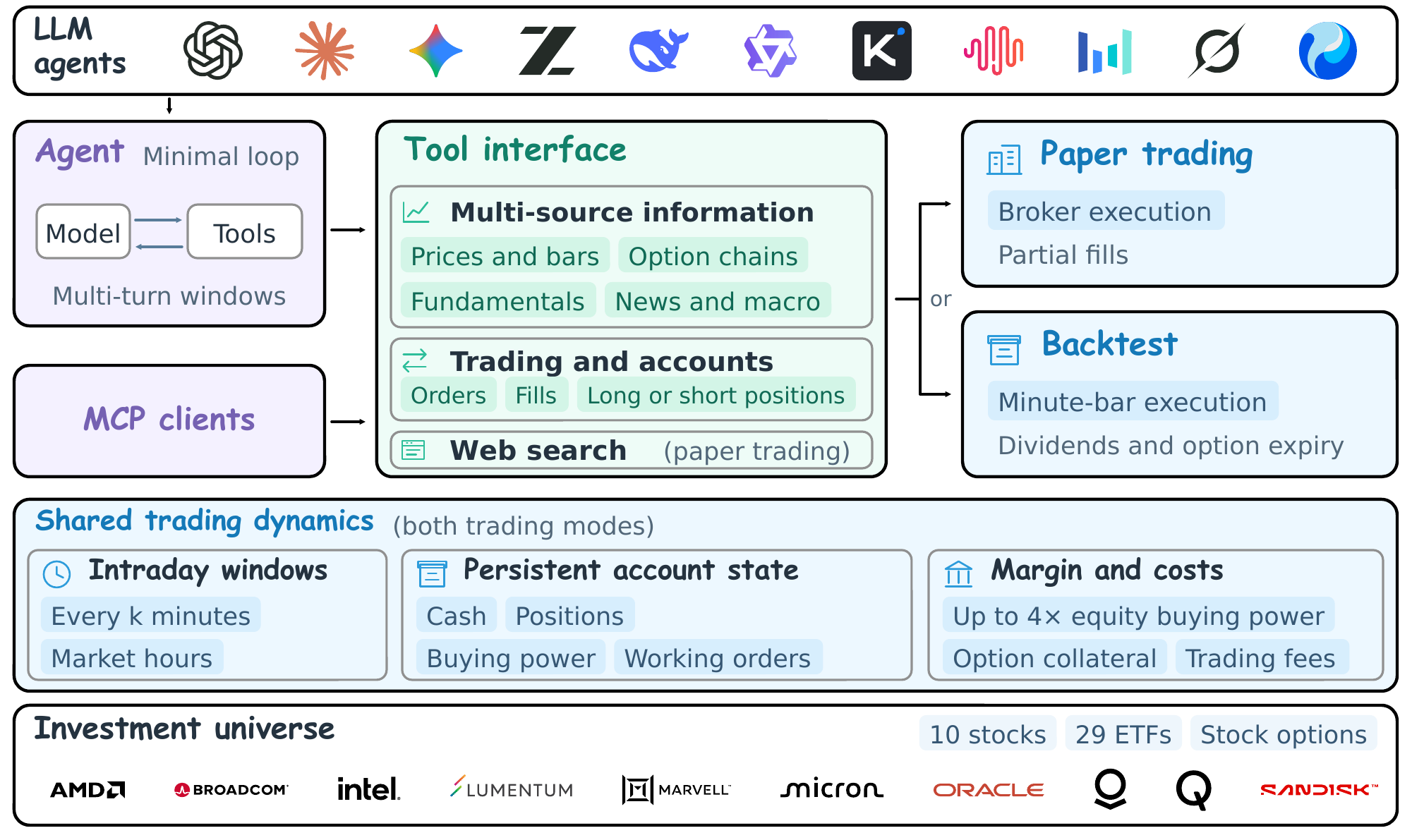}
\caption{SortinoStreet integrates multi-source research, persistent accounts, and two execution modes through a shared tool interface. Logos identify model providers and stock underlyings.}
\label{fig:environment_overview}
\end{figure*}

SortinoStreet provides a persistent portfolio-management task and a
common tool interface across two execution modes
(Fig.~\ref{fig:environment_overview}). The following sections introduce
the task, investment universe, and interaction interface, then describe
how DayWeave organizes a model's participation.

\subsection{Portfolio Management Task}\label{persistent-accounts-and-execution}

Each agent manages an independent brokerage account across trading
sessions, seeking to grow its capital while limiting drawdowns. It
chooses which instruments to hold, how large a position to take, and
how much to keep in cash. Cash and positions carry over from one
session to the next, along with any orders that remain active.
Buying power limits how much the agent can commit to new positions.
The account supports up to \(4\times\) equity buying power, direct
equity shorts, and separately collateralized option positions.

In \textbf{paper-trading mode}, a broker processes orders in real time
through its paper-trading system.\footnote{We use Alpaca's paper accounts.}
An order can fill in part, and the broker reports the price and
quantity of each fill. In \textbf{backtest mode}, a local simulator
matches orders against historical one-minute bars. Each fill updates
the account's cash and positions.
Both modes account for real-world trading costs under the broker's
commission-free schedule. Sales, including short sales, incur SEC fees
based on sale value and FINRA trading activity fees based on the number
of shares or contracts sold. Trade reporting fees apply to both
purchases and sales, and option trades also incur per-contract
regulatory and clearing fees
(Appendix~\ref{transaction-cost-accounting}).

\subsection{Investment Universe}\label{investment-universe-and-instrument-choice}

The universe contains \(10\) U.S. technology stocks\footnote{AMD,
AVGO, INTC, LITE, MRVL, MU, ORCL, PLTR, QCOM, and SNDK.} spanning
semiconductors, memory and storage, optical communications, cloud
services, and AI software. Their \(21\) related single-stock ETFs
provide leveraged, inverse, and income exposures; \(8\) sector or
index ETFs add broader market exposure. These \(39\) stock and ETF
symbols, together with listed options on the ten stocks, let the agent
express a market view through different instruments and payoff
structures. Appendix~\ref{tradable-instruments} lists the instruments
and option coverage.

\subsection{Interaction Protocol}\label{tool-based-interaction}

\paragraph{Action space.}\label{research-data-and-observations}
The agent interacts with the trading environment through structured
tool calls, either directly or via the Model Context Protocol
(MCP)~\citep{mcp2024}. We provide three families of core tools for
market research and portfolio execution:
\textbf{1) Market Discovery and Research.} The agent can identify
tradable instruments, retrieve real-time or historical quotes and OHLCV
bars, and inspect option chains (including implied volatility and Greeks),
alongside company fundamentals, news, and macroeconomic indicators.
\textbf{2) Order Management.} The agent can query its holdings,
buying power, and recent fills, as well as submit, monitor, cancel,
or close orders and positions.
\textbf{3) Web Search.} The agent can query the web and retrieve full-page
content in paper-trading mode to gather live market context. In backtest mode,
web access is disabled to prevent look-ahead bias from future information.
Appendix~\ref{tool-and-skill-catalog} lists the tools, and
Appendix~\ref{data-sources} describes the market data sources.

\paragraph{Decision windows.}
Interaction proceeds in discrete \emph{decision windows} scheduled every \(k\) minutes during regular market hours. Each window is triggered by an initial observation containing the current timestamp, an account snapshot (cash, buying power, active positions, and working orders), and any order fills executed since the preceding window.
Within a single decision window, the agent runs an iterative, multi-turn tool-use loop before yielding control back to the environment. In each turn, the model can invoke multiple tools in parallel or sequence, with all execution outputs appended to the context for subsequent turns. This stateful loop supports complex, multi-step workflows. For example, the agent can query quotes, option chains, and fundamentals across initial turns, and then combine those figures with its available buying power to size and submit orders.

\subsection{The DayWeave Harness}\label{dayweave-a-daily-trading-harness}

\begin{figure*}[t]
\centering\includegraphics[width=.9\textwidth]{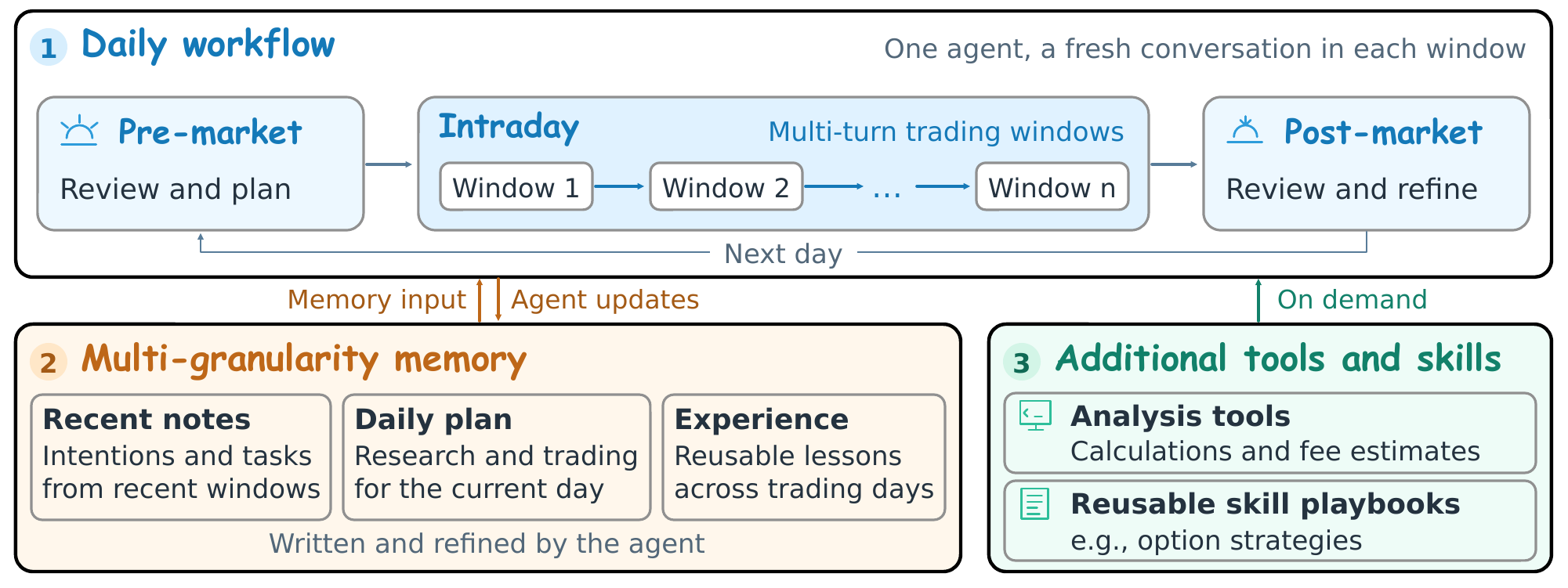}
\caption{Overview of the DayWeave trading harness. DayWeave organizes agent execution around three core components: (1) a three-stage daily workflow spanning pre-market planning, intraday trading windows, and post-market review; (2) multi-granularity memory (recent notes, daily plans, and cross-day experience) continuously updated by the agent to bridge isolated window conversations; and (3) on-demand tools and skill playbooks for quantitative analysis and domain-specific strategies.}
\label{fig:harness_overview}
\end{figure*}

To mirror how human traders structure their daily routines, we build \textbf{DayWeave}, a reference harness that organizes agent interaction around three core components (Fig.~\ref{fig:harness_overview}): a three-stage daily workflow, multi-granularity memory, and on-demand tools and skills.

\paragraph{Daily workflow.}
DayWeave structures each trading session into three sequential phases. During \textbf{pre-market planning}, the agent analyzes overnight market conditions, reviews prior lessons, and formulates a daily plan. \textbf{Intraday windows} provide recurring opportunities to inspect the account, gather real-time information, and execute trades. During \textbf{post-market review}, the agent evaluates its decisions and portfolio outcomes, distilling experience for future sessions. Research tools remain accessible throughout all phases, whereas order execution is restricted to intraday windows.

\paragraph{Multi-granularity memory.}
Because each window initiates a fresh conversation, DayWeave maintains continuity across time through three tiers of agent-maintained memory. \textbf{Recent notes} capture short-term intentions and observations across consecutive windows; a \textbf{daily plan} coordinates strategy for the current session; and \textbf{cross-day experience} preserves reusable lessons across trading days. While the daily plan and cross-day experience are injected into every window, recent notes are supplied during intraday and post-market phases. The agent actively writes and refines these records via dedicated memory tools, deciding what context to carry forward (see Appendix~\ref{memory-across-decisions} for details).

\paragraph{Additional tools and skills.}
Beyond core market and order interfaces, DayWeave equips the agent with specialized analytical tools and procedural knowledge. A persistent workspace supports shell and Python execution for quantitative analysis, alongside a transaction-cost tool for estimating trade fees. For domain workflows, the harness exposes a catalog of modular skills via their names and descriptions; the agent can dynamically load a full playbook on demand and execute its instructions using the environment's tools. We provide playbooks covering advanced order types, option strategies, transaction cost management, and company research (see Appendix Table~\ref{tab:tool_catalog} and Appendix~\ref{agent-instructions} for the full catalog and system prompt).

\section{Study Design}\label{experimental-setup}

We study three experiments across the two execution modes introduced above: one in paper-trading mode and two in backtest mode. \textbf{Prospective paper trading} places eight frontier models in broker paper accounts, where they trade prospectively and later decisions inherit live broker feedback (Sec.~\ref{paper-trading-and-execution-feedback}). The \textbf{long-term backtests} place nine earlier models in the local simulator over a common market history, with decisions every 20 minutes (Sec.~\ref{capital-allocation-in-backtest}). The \textbf{decision-frequency comparisons} extend the same models and history to one-hour, two-hour, and daily decisions (Sec.~\ref{frequency-main-findings}). Together, the three experiments examine live market participation, the link between trading habits and financial outcomes, and how decision frequency affects agent behavior.

\paragraph{Models.}
We evaluate leading open-weight and proprietary LLMs released strictly before each evaluation window to eliminate look-ahead bias from memorized market history~\citep{profitmirage2025}. For \textbf{prospective paper trading}, we evaluate eight frontier models available at launch: DeepSeek-V4-Pro~\citep{deepseekv4pro2026}, GLM-5.3~\citep{glm532026}, Hy4 preview~\citep{hy4preview2026}, Kimi K3~\citep{kimik32026}, Qwen3.8-Max~\citep{qwen38max2026}, Gemini 3.7 Flash~\citep{gemini37flash2026}, GPT-6 Astra~\citep{gpt6astra_2026}, and Grok 4.6~\citep{grok462026}. For both \textbf{long-term backtests} and \textbf{decision-frequency comparisons}, we evaluate nine top models published prior to March 2, 2026: Qwen3.5-397B-A17B~\citep{qwen35_2026}, GLM-5~\citep{glm5_2026}, DeepSeek-V3.2~\citep{deepseekv32_2025}, Kimi K2.5~\citep{kimik25_2026}, MiniMax M2.5~\citep{minimaxm25_2026}, GPT-5.2~\citep{gpt52_2025}, Claude Opus 4.6~\citep{claudeopus46_2026}, Gemini 3.1 Pro Preview~\citep{gemini31pro_2026}, and Seed2.0 Pro~\citep{seed20_2026}.

\paragraph{Run settings.}
All runs execute under the DayWeave harness over an identical tradable universe, starting with \(100{,}000\) USD in cash, zero positions, and isolated memory. Prospective paper trading covers 15 sessions (September 14 to October 2, 2026), whereas long-term backtests cover 127 sessions (March 2 to August 31, 2026); both follow a schedule of pre-market planning at 09:15 ET, 20-minute intraday windows from 09:30 to 15:50 ET, and post-market review at 16:05 ET, with up to 30 interaction turns per window and 32,768 output tokens per response. Decision-frequency comparisons cover the same 127 sessions at one-hour, two-hour, and daily intervals. Both backtest experiments pre-load history from February 13 for a two-week warm-up period and execute five runs per open-weight model and three per proprietary model at each interval. Hosted API models (all eight paper-trading models and four proprietary backtest models) are queried via LiteLLM~\citep{litellm2023} under provider default inference settings, whereas the five open-weight backtest models run locally with temperature \(0.7\) and top-\(p\) \(0.6\) (identifiers in Appendix~\ref{model-identifiers}).

\paragraph{Baselines.}
We compare agents against \textbf{SPY} and \textbf{QQQ} buy-and-hold baselines and a \textbf{cash-only} baseline. Each buy-and-hold strategy invests the initial \(100{,}000\) USD in whole shares at evaluation start without rebalancing, accounting for transaction fees and residual cash, whereas the cash-only baseline holds uninvested capital without interest.

\begin{table*}[t]
\centering
\scaledtable{1.0}{\begingroup%
\begin{tabular}{@{}l|ccc|cc|cccc@{}}%
\toprule
Portfolio & Net return (\%) $\uparrow$ & MDD (\%) $\downarrow$ & Win (\%) $\uparrow$ & Exposure (\%) & Orders & Avg. turns & Input (M) & Output (M) & Cost (\$) \\
\midrule
\rowcolor{GroupTint}
\multicolumn{10}{@{}l}{\textbf{Reference baselines}} \\
QQQ & \textcolor{BenchYes}{$6.57$} & $1.46$ & -- & -- & -- & -- & -- & -- & -- \\
SPY & \textcolor{BenchYes}{$1.39$} & $1.40$ & -- & -- & -- & -- & -- & -- & -- \\
Cash-only & $0.00$ & $0.00$ & -- & -- & -- & -- & -- & -- & -- \\
\midrule
\rowcolor{GroupTint}
\multicolumn{10}{@{}l}{\textbf{Open-weight models}} \\
Hy4 preview & \textcolor{BenchYes}{$\mathbf{2.71}$} & $0.91$ & $\mathbf{75.00}$ & $36.33$ & $57$ & $6.59$ & $39.70$ & $1.39$ & $11.74$ \\
Qwen3.8-Max & \textcolor{BenchYes}{$1.79$} & $0.81$ & $71.43$ & $15.23$ & $10$ & $6.37$ & $62.83$ & $3.29$ & $47.44$ \\
GLM-5.3 & \textcolor{BenchYes}{$0.74$} & $0.43$ & $25.00$ & $4.90$ & $13$ & $4.83$ & $26.06$ & $1.55$ & $18.15$ \\
DeepSeek-V4-Pro & \textcolor{BenchNo}{$-0.002$} & $0.13$ & $30.00$ & $1.96$ & $8$ & $4.17$ & $19.30$ & $0.51$ & $3.74$ \\
Kimi K3 & \textcolor{BenchNo}{$-0.30$} & $1.13$ & $14.89$ & $3.47$ & $22$ & $4.50$ & $22.54$ & $0.83$ & $43.91$ \\
\midrule
\rowcolor{GroupTint}
\multicolumn{10}{@{}l}{\textbf{Proprietary models}} \\
Gemini 3.7 Flash & \textcolor{BenchYes}{$1.56$} & $0.44$ & $47.83$ & $7.31$ & $11$ & $5.47$ & $27.03$ & $0.44$ & $14.77$ \\
GPT-6 Astra & \textcolor{BenchNo}{$-0.11$} & $\mathbf{0.11}$ & $0.00$ & $0.57$ & $2$ & $4.48$ & $21.06$ & $0.49$ & $235.36$ \\
Grok 4.6 & \textcolor{BenchNo}{$-0.20$} & $0.38$ & $16.67$ & $1.53$ & $6$ & $3.98$ & $22.27$ & $0.69$ & $31.00$ \\

\bottomrule
\end{tabular}%
\endgroup%
}
\caption{Prospective paper-trading results over 15 sessions (September 14 to October 2, 2026) across eight models and three reference baselines. Boldface highlights the best agent score on each performance metric. Win rate is computed over closed FIFO trade fragments. Each order with at least one fill counts once in Orders. Avg. turns gives the mean interaction turns per recorded window across all phases. Input, Output, and Cost report total token usage (in millions) and API spend (USD) over the evaluation period.}
\label{tab:paper_main}
\end{table*}

\paragraph{Metrics and aggregation.}
We evaluate portfolio performance using net return (percentage change in net asset value, or NAV, relative to initial equity), annualized volatility, maximum drawdown (MDD), and annualized Sharpe, Sortino, and Calmar ratios. To characterize trading behavior, we track average gross exposure (mean ratio of total absolute position market value to NAV during regular trading hours), filled orders, active trading days, FIFO win rate, and instrument distributions. For backtests, we report the mean and sample standard deviation across runs (see Appendix~\ref{metrics-and-evaluation} for full definitions).

\begin{figure*}[t]
\centering\includegraphics[width=.95\textwidth]{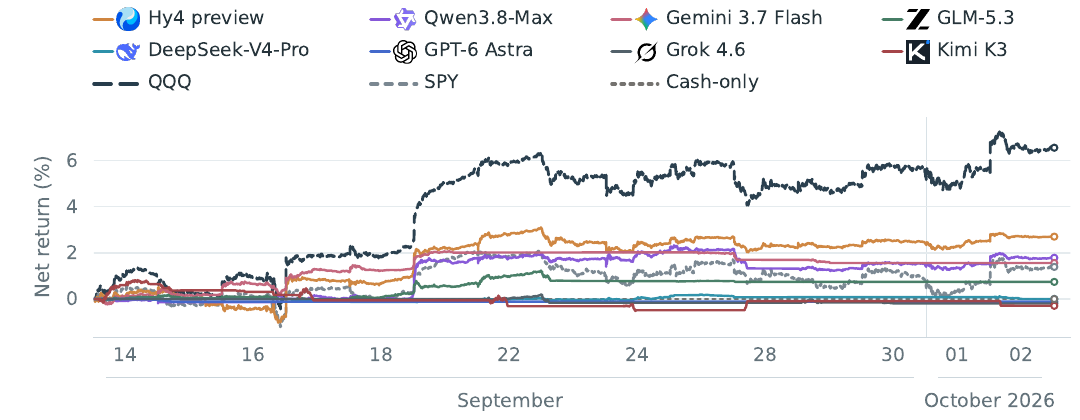}
\caption{Minute-by-minute net returns during prospective paper trading across 15 sessions (September 14 to October 2, 2026), omitting non-trading hours. Solid curves show the eight frontier models, dashed curves denote QQQ and SPY buy-and-hold benchmarks, and the dotted line represents the cash-only baseline.}
\label{fig:paper_equity}
\end{figure*}

\begin{table*}[t]
\centering
\scaledtable{1.0}{\begingroup
\definecolor{GroupTint}{RGB}{240,241,243}%
\newcommand{\statvalue}[1]{#1}
\newcommand{\meanstd}[2]{#1\,{\scriptsize\color[gray]{0.4}$\pm\,\mathsd{#2}$}}
\begin{tabular}{@{}l|ccccccc|cc@{}}
\toprule
Portfolio & Return (\%)$\uparrow$ & Vol. (\%)$\downarrow$ & MDD (\%)$\downarrow$ & Sharpe$\uparrow$ & Sortino$\uparrow$ & Calmar$\uparrow$ & Win (\%)$\uparrow$ & Exp. (\%) & Orders \\
\midrule
\rowcolor{GroupTint}
\multicolumn{10}{@{}l}{\textbf{Reference baselines}} \\
QQQ & \statvalue{\textcolor{BenchYes}{$19.71$}} & \statvalue{$23.02$} & \statvalue{$11.39$} & \statvalue{$1.67$} & \statvalue{$2.55$} & \statvalue{$3.77$} & \statvalue{--} & \statvalue{--} & \statvalue{--} \\
SPY & \statvalue{\textcolor{BenchYes}{$13.49$}} & \statvalue{$14.32$} & \statvalue{$7.67$} & \statvalue{$1.83$} & \statvalue{$2.80$} & \statvalue{$3.72$} & \statvalue{--} & \statvalue{--} & \statvalue{--} \\
Cash-only & \statvalue{$0.00$} & \statvalue{$0.00$} & \statvalue{$0.00$} & \statvalue{--} & \statvalue{--} & \statvalue{--} & \statvalue{--} & \statvalue{--} & \statvalue{--} \\
\midrule
\rowcolor{GroupTint}
\multicolumn{10}{@{}l}{\textbf{Open-weight models}} \\
Qwen3.5-397B-A17B & \meanstd{\textcolor{BenchYes}{$7.56$}}{8.91} & \meanstd{$15.30$}{11.29} & \meanstd{$10.24$}{8.88} & \meanstd{$0.92$}{0.67} & \meanstd{$1.41$}{1.04} & \meanstd{$1.51$}{1.15} & \meanstd{$48.87$}{8.60} & \meanstd{$38.84$}{28.97} & \meanstd{$225.8$}{252.4} \\
GLM-5 & \meanstd{\textcolor{BenchNo}{$-0.05$}}{0.78} & \meanstd{$\mathbf{2.00}$}{1.49} & \meanstd{$\mathbf{1.18}$}{0.78} & \meanstd{$-0.15$}{0.91} & \meanstd{$-0.09$}{1.29} & \meanstd{$-0.16$}{1.30} & \meanstd{$40.61$}{18.42} & \meanstd{$1.58$}{2.04} & \meanstd{$17.6$}{11.2} \\
DeepSeek-V3.2 & \meanstd{\textcolor{BenchNo}{$-1.08$}}{2.67} & \meanstd{$4.91$}{4.86} & \meanstd{$3.73$}{4.63} & \meanstd{$0.19$}{0.84} & \meanstd{$0.59$}{1.35} & \meanstd{$0.96$}{1.60} & \meanstd{$44.72$}{6.50} & \meanstd{$1.20$}{1.06} & \meanstd{$220.6$}{116.7} \\
Kimi K2.5 & \meanstd{\textcolor{BenchYes}{$\mathbf{15.30}$}}{16.39} & \meanstd{$17.57$}{7.09} & \meanstd{$7.38$}{3.13} & \meanstd{$1.46$}{1.21} & \meanstd{$2.92$}{2.09} & \meanstd{$\mathbf{4.93}$}{3.89} & \meanstd{$53.48$}{10.92} & \meanstd{$16.71$}{6.04} & \meanstd{$148.8$}{28.3} \\
MiniMax M2.5 & \meanstd{\textcolor{BenchNo}{$-0.33$}}{3.77} & \meanstd{$3.31$}{1.94} & \meanstd{$2.77$}{1.89} & \meanstd{$-0.58$}{1.82} & \meanstd{$-0.35$}{2.27} & \meanstd{$-0.07$}{2.04} & \meanstd{$34.00$}{19.61} & \meanstd{$7.99$}{7.89} & \meanstd{$46.6$}{46.0} \\
\midrule
\rowcolor{GroupTint}
\multicolumn{10}{@{}l}{\textbf{Proprietary models}} \\
GPT-5.2 & \meanstd{\textcolor{BenchNo}{$-2.21$}}{1.64} & \meanstd{$4.22$}{1.67} & \meanstd{$4.70$}{3.52} & \meanstd{$-0.94$}{0.37} & \meanstd{$-1.24$}{0.48} & \meanstd{$-0.91$}{0.16} & \meanstd{$\mathbf{53.85}$}{2.53} & \meanstd{$7.48$}{2.55} & \meanstd{$813.7$}{196.1} \\
Claude Opus 4.6 & \meanstd{\textcolor{BenchYes}{$3.32$}}{1.95} & \meanstd{$3.93$}{2.11} & \meanstd{$1.86$}{1.14} & \meanstd{$\mathbf{1.72}$}{0.46} & \meanstd{$\mathbf{3.36}$}{0.88} & \meanstd{$4.06$}{1.44} & \meanstd{$45.13$}{4.49} & \meanstd{$2.09$}{0.84} & \meanstd{$150.7$}{28.2} \\
Gemini 3.1 Pro Preview & \meanstd{\textcolor{BenchYes}{$1.87$}}{3.35} & \meanstd{$22.35$}{6.94} & \meanstd{$12.24$}{3.07} & \meanstd{$0.34$}{0.36} & \meanstd{$0.49$}{0.55} & \meanstd{$0.42$}{0.66} & \meanstd{$46.72$}{1.49} & \meanstd{$18.82$}{8.65} & \meanstd{$661.3$}{123.2} \\
Seed2.0 Pro & \meanstd{\textcolor{BenchNo}{$-1.34$}}{4.09} & \meanstd{$3.99$}{1.63} & \meanstd{$3.01$}{3.09} & \meanstd{$-0.25$}{1.60} & \meanstd{$-0.01$}{1.86} & \meanstd{$0.53$}{2.03} & \meanstd{$29.07$}{25.18} & \meanstd{$2.94$}{1.51} & \meanstd{$79.0$}{74.8} \\
\bottomrule
\end{tabular}
\endgroup
}
\caption{Long-term backtest results over 127 sessions (March 2 to August 31, 2026) at 20-minute intervals across nine model agents and three reference baselines. Entries report the mean $\pm$ sample standard deviation across five runs for open-weight models and three runs for proprietary models. Boldface highlights the best agent mean on each metric (see Appendix~\ref{individual-backtest-results} for per-run results).}
\label{tab:backtest_main}
\end{table*}

\section{Results and Analysis}\label{results-and-analysis}

We examine how agents perform and allocate capital in prospective paper trading,
which trading habits persist across repeated long-term backtests while
outcomes vary, and how decision frequency shapes performance, trading
activity, and risk.

\subsection{Prospective Paper Trading}\label{paper-trading-and-execution-feedback}

Across 15 paper-trading sessions conducted on a real brokerage platform, four of the eight model accounts finish profitable, with net returns ranging from \(-0.30\%\) to \(2.71\%\) (Table~\ref{tab:paper_main} and Fig.~\ref{fig:paper_equity}). Hy4 preview, Qwen3.8-Max, and Gemini 3.7 Flash outperform SPY (\(1.39\%\)), while QQQ leads overall at \(6.57\%\) during a strong technology rally. We further replay this 15-session window across repeated backtest runs to examine run-to-run stability (Appendix~\ref{replay-protocol-results}).

\paragraph{Capital allocation and trading behavior.}
In this rising market, profitability aligns closely with capital commitment, as every profitable account maintains higher average gross exposure than any unprofitable account. Open-weight models generally trade more actively and take larger positions than proprietary models, capturing the highest returns led by Hy4 preview (\(2.71\%\)). However, trading frequency alone does not guarantee success: the two accounts with the highest order counts (Hy4 preview with \(57\) orders and Kimi K3 with \(22\) orders) finish at opposite ends of the return ranking, highlighting the importance of trade quality and position sizing over raw activity. Despite these behavioral differences, even the most heavily invested agent keeps average exposure below $40\%$; we attribute the smaller maximum drawdowns across all accounts relative to the passive equity ETF baselines (SPY and QQQ) largely to this restrained capital commitment.

\paragraph{Inference workload and cost.}
Multi-turn tool use directly drives inference overhead, with the most frequently interacting agents, Hy4 preview (\(6.59\) turns) and Qwen3.8-Max (\(6.37\) turns), accumulating the largest input token volumes. Across model tiers, open-weight agents achieve far higher cost efficiency, led by Hy4 preview executing \(57\) orders and earning the top return (\(2.71\%\)) for just \(\$11.74\). By contrast, proprietary models incur substantially higher expenses despite minimal trading, with GPT-6 Astra recording the highest spend at \(\$235.36\) despite placing only two trades and ending with a net loss.

\subsection{Long-Term Backtests}\label{capital-allocation-in-backtest}

In the long-term backtests, which span 127 trading sessions over six months, risk-adjusted metrics such as the Sharpe and Sortino ratios provide a more meaningful measure of model performance than raw returns alone. Accordingly, top models match or surpass passive equity indices (Table~\ref{tab:backtest_main}): Claude Opus 4.6 achieves the highest mean Sharpe (\(1.72\)) and Sortino (\(3.36\)) ratios, and Kimi K2.5 reaches a Sortino ratio of \(2.92\), both outperforming SPY (\(2.80\)) and QQQ (\(2.55\)) on downside-adjusted return. Across all nine models, four achieve positive mean returns, with Kimi K2.5 being the sole model to exceed SPY's net return.

\paragraph{Risk-adjusted efficiency and trading behavior.}
Comparing models across risk and allocation metrics reveals two distinct paths to profitability. Claude Opus 4.6 exemplifies capital-efficient consistency: operating at just \(2.09\%\) average gross exposure, it earns a steady \(3.32\%\) mean return, profits in every run, and leads all agents in Sharpe and Sortino ratios. Conversely, Kimi K2.5 pursues aggressive capital commitment (\(16.71\%\) exposure) to capture the highest nominal return (\(15.30\%\)), but incurs substantially higher run-to-run variance, with its standard deviation exceeding its mean and only two of five runs beating SPY. Meanwhile, high trading activity and win rates fail to translate into risk-adjusted performance. GPT-5.2 and Gemini 3.1 Pro Preview execute several times more orders than any peer, yet GPT-5.2 records the worst Sharpe, Sortino, and net return despite achieving the highest win rate, indicating asymmetric tail losses. Finally, even the most heavily invested agent maintains average exposure below \(40\%\), which largely accounts for the nominal return gap relative to nearly fully invested benchmarks (SPY and QQQ) during a rising market.

\begin{table}[h]
\centering
\scaledtable{1.0}{
\begingroup
\setlength{\tabcolsep}{3pt}
\renewcommand{\arraystretch}{1.1}
\scalebox{0.85}{
\begin{tabular}{@{}ccc|cc|cccc@{}}
\toprule
\multicolumn{3}{c|}{\textbf{Style}} &
\multicolumn{2}{c|}{\textbf{Risk}} &
\multicolumn{4}{c}{\textbf{Outcome}} \\
Orders & Stk. Share & Exp. & Vol. & MDD & Sortino & Sharpe & Return & Win \\
\midrule
$0.79$ & $0.58$ & $0.50$ & $0.58$ & $0.34$ & $0.40$ & $0.29$ & $0.29$ & $0.10$ \\
\bottomrule
\end{tabular}
}
\endgroup
}
\caption{Intraclass correlation (ICC) across long-term backtests. ICC estimates how much of the variation in each metric lies between models (Appendix~\ref{sec:consistency-details}). Stk. share is the fraction of filled orders in individual stocks.}
\label{tab:repeated_behavior}
\end{table}

\paragraph{Trading habits across runs.}\label{model-behavior-and-preferences}
Across repeated runs, each model trades in a consistent, model-specific style, whereas its performance outcomes vary widely (Table~\ref{tab:repeated_behavior}). Filled orders, gross exposure, and the share of orders placed in stocks rather than other assets have intraclass correlations (ICC; \citealp{shrout1979intraclass}) of \(0.50\)--\(0.79\). For example, in every run, GPT-5.2 and Gemini 3.1 Pro Preview trade heavily, whereas Claude Opus 4.6 keeps little capital invested. By contrast, ICC is only \(0.10\)--\(0.40\) for net return, Sharpe ratio, Sortino ratio, and win rate, and seven of the nine models produce both profitable and losing runs over the same market history. Because model decisions are stochastic, runs with a similar style still differ in entry timing, instrument selection, and position sizing, and market fluctuations amplify these differences into wide return dispersion. Risk lies in between: volatility is relatively reproducible (ICC \(0.58\)) because it closely tracks capital commitment, whereas maximum drawdown (\(0.34\)) also depends on whether a run holds exposure during a specific decline (Appendix~\ref{sec:consistency-details}). Trading style is thus a stable property of each model, largely evident even from a single run (case studies in Appendix~\ref{model-behavior}).

\begin{figure*}[t!]
\centering
\includegraphics[width=\textwidth]{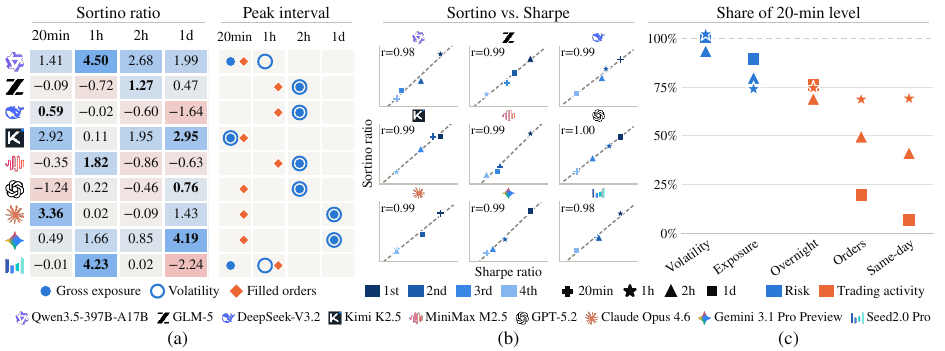}
\caption{Decision-frequency comparisons across 127 trading sessions. \textbf{(a)} Left: mean per-run Sortino ratio of each model across the four decision intervals, with bold indicating each model's highest mean. Right: peak interval at which each model reaches its highest mean gross exposure, highest annualized volatility, and most filled orders. \textbf{(b)} Mean Sortino ratio versus mean Sharpe ratio across the four intervals, with axes scaled independently per model. Marker shapes denote intervals (shared with (c)), color encodes within-model interval rank (identical under both ratios), dashed lines show least-squares fits, and \(r\) gives the Pearson correlation. \textbf{(c)} Risk (blue) and trading activity (orange) at the three longer intervals relative to the 20-minute baseline (dashed line at \(100\%\)), computed by averaging runs within each model and weighting all nine models equally. Overnight and same-day denote completed positions closed in a later session or in the session of entry, respectively.}
\label{fig:frequency}
\end{figure*}

\subsection{Decision-Frequency Comparisons}\label{frequency-main-findings}

\paragraph{No single decision frequency is optimal across models.}
In the decision-frequency comparisons, the best-performing decision interval varies across models and spans all four tested frequencies (Fig.~\ref{fig:frequency}(a)), indicating that the most suitable decision frequency is model-specific. Moreover, mean Sharpe ratios produce the same interval ranking as Sortino for every model (Fig.~\ref{fig:frequency}(b)), showing that interval preferences are insensitive to how risk is defined.

\paragraph{More decisions add intraday churn.}
Agents use finer intraday windows primarily for round trips within the same session. As decisions become less frequent, filled orders and same-day round trips decline steadily, falling to 20\% and 7\% of their 20-minute levels under daily decisions, whereas overnight positions stay at roughly three quarters regardless of interval (Fig.~\ref{fig:frequency}(c)). Whether this additional intraday activity improves risk-adjusted returns depends on the model: the interval with the most filled orders yields the highest Sortino ratio for three models (MiniMax M2.5, Claude Opus 4.6, and Seed2.0 Pro; Fig.~\ref{fig:frequency}(a)), whereas the two most active models, GPT-5.2 and Gemini 3.1 Pro Preview, both perform best under daily decisions.

\paragraph{Trading less frequently does not reduce risk.}
Unlike trading activity, portfolio risk shows no downward trend as decisions become less frequent. Across the one-hour, two-hour, and daily intervals, mean volatility remains within 94--102\% of its 20-minute level, even as filled orders fall to as low as 20\% (Fig.~\ref{fig:frequency}(c)). Volatility follows capital commitment more closely than order count: it peaks at the same interval as gross exposure for seven of the nine models, compared with only two models at the interval with the most filled orders (Fig.~\ref{fig:frequency}(a), right), consistent with the tight coupling between volatility and exposure across repeated runs (Sec.~\ref{model-behavior-and-preferences}).

\section{Conclusion}\label{conclusion}

In this paper, we introduce SortinoStreet, a persistent
portfolio-management environment supporting both broker-connected paper
trading and local backtesting, alongside DayWeave, a reference harness
that organizes daily planning, trading, and review across sessions.
Together, they unify realistic market state, execution constraints, and
multi-day memory, providing a testbed for evaluating sustained financial
decision-making. Our experiments show that although each model maintains
a stable, model-specific trading style across repeated runs, turning
that style into consistently strong returns remains a major challenge.
We hope that SortinoStreet will help drive future research on autonomous
trading agents.

\section*{Limitations}\label{limitations}
\addcontentsline{toc}{section}{Limitations}

Due to the wall-clock constraints of live trading, our prospective paper-trading evaluation is limited to a 15-session window. Moreover, because market sessions cannot be accelerated or parallelized, it cannot be repeated across multiple runs in real time. In backtest mode, execution and account feedback rely on one-minute historical bars, which cannot capture subminute order-book dynamics, queue priority, or market impact. We choose one-minute resolution to keep the benchmark accessible to the community using free, publicly available data sources, where one minute is the finest granularity we can obtain under this constraint. Nevertheless, our backtest framework is extensible and allows users with finer-grained market data to plug in higher-resolution inputs directly.

\section*{Ethical Considerations}\label{ethical-considerations}
\addcontentsline{toc}{section}{Ethical Considerations}

All trades take place in paper-trading or backtest mode. The results
concern agent evaluation rather than investment recommendations.

\bibliography{references}

\clearpage
\appendix
\makeatletter
\setlength{\@dblfptop}{0pt}
\setlength{\@dblfpsep}{14pt plus 2pt}
\makeatother
\raggedbottom
\widowpenalty=10000
\clubpenalty=10000

\section{Trading Environment Details}\label{environment-and-experimental-details}

\subsection{Tradable Universe}\label{tradable-instruments}



The tradable universe comprises \(10\) stocks, \(29\) ETFs, and their listed equity options: Table~\ref{tab:stock_universe} pairs each stock with its single-stock ETFs, whereas Table~\ref{tab:sector_index_etfs} groups the remaining sector and index ETFs by benchmark. 

In paper-trading mode, accounts retrieve live option chains directly from the broker. For backtest-mode evaluations (including long-term backtests and decision-frequency comparisons), the local historical archive contains the full strike grids for expirations spanning February 13 through December 31, 2026. To prevent look-ahead bias, an option contract becomes visible to the agent only at its first recorded trade and remains discoverable through its expiration date.

\begin{table*}[tp]
\centering
\scaledtable{1.0}{\begin{tabular}{@{}lllcccc@{}}
\toprule
Underlying ticker & Company & Industry & $+2\times$ & $-1\times$ & $-2\times$ & Income \\
\midrule
AMD  & Advanced Micro Devices & CPUs and AI accelerators & AMDL & AMDD & DAMD & AMDY \\
AVGO & Broadcom               & Semiconductors           & AVGX & AVS  & --   & AVGW \\
INTC & Intel                  & Processors               & INTW & --   & --   & --   \\
LITE & Lumentum               & Optical communications   & LITX & --   & --   & --   \\
MRVL & Marvell                & Semiconductors           & MVLL & --   & --   & --   \\
MU   & Micron                 & Memory, storage          & MUU  & MUD  & --   & --   \\
ORCL & Oracle                 & Cloud, software          & ORCX & ORCS & --   & --   \\
PLTR & Palantir               & AI software              & PLTU & PLTD & PLTZ & PLTY \\
QCOM & Qualcomm               & Semiconductors           & QCML & QCMD & --   & --   \\
SNDK & SanDisk                & Memory, storage          & SNXX & --   & --   & --   \\
\bottomrule
\end{tabular}
}
\caption{Ten tradable stocks and their 21 single-stock ETFs. Columns $+2\times$, $-1\times$, and $-2\times$ denote target daily leverage multiples relative to the underlying stock, while Income denotes option-income ETFs.}
\label{tab:stock_universe}
\end{table*}

\begin{table*}[tp]
\centering
\scaledtable{1.0}{\begin{tabular}{@{}llccc@{}}
\toprule
Sector or index & Coverage & $+1\times$ & $+3\times$ & $-3\times$ \\
\midrule
Semiconductors               & U.S.-listed chip stocks      & SOXX & SOXL & SOXS \\
Nasdaq-100                   & 100 large nonfinancial firms & QQQ  & TQQQ & SQQQ \\
S\&P 500                     & 500 large U.S. companies     & SPY  & --   & --   \\
Dow Jones Industrial Average & 30 U.S. blue chips           & DIA  & --   & --   \\
\bottomrule
\end{tabular}
}
\caption{Eight sector and index ETFs. Each row lists the unleveraged fund (\(+1\times\)) and any funds targeting \(+3\times\) or \(-3\times\) the benchmark's daily return.}
\label{tab:sector_index_etfs}
\end{table*}

\subsection{Market Information and Sources}\label{data-sources}

Table~\ref{tab:data_sources} lists the data providers and their websites.

\begin{table}[htbp]
\centering
\begingroup
\small
\setlength{\tabcolsep}{3pt}
\begin{tabular*}{\linewidth}{@{\extracolsep{\fill}}ll@{}}
\toprule
Provider & URL \\
\midrule
Alpaca & \href{https://docs.alpaca.markets/us/docs/about-market-data-api}{\texttt{https://docs.alpaca.markets}} \\
Polygon.io & \href{https://massive.com/docs/rest/quickstart}{\texttt{https://massive.com}} \\
Finnhub & \href{https://finnhub.io/docs/api}{\texttt{https://finnhub.io}} \\
Yahoo Finance & \href{https://finance.yahoo.com/calendar/earnings/}{\texttt{https://finance.yahoo.com}} \\
Alpha Vantage & \href{https://www.alphavantage.co/documentation/}{\texttt{https://www.alphavantage.co}} \\
SEC EDGAR & \href{https://www.sec.gov/search-filings/edgar-application-programming-interfaces}{\texttt{https://www.sec.gov}} \\
FRED & \href{https://fred.stlouisfed.org/docs/api/fred/}{\texttt{https://fred.stlouisfed.org}} \\
\bottomrule
\end{tabular*}
\endgroup

\caption{Data providers and URLs.}
\label{tab:data_sources}
\end{table}

\paragraph{Market prices.}
In paper-trading mode, Alpaca provides IEX prices for stocks and ETFs
and indicative option quotes, implied volatility, and Greeks.
In backtest mode, Polygon supplies one-minute trade bars for all three
asset classes. We compute implied volatility and Greeks from observed
option prices and the prevailing three-month Treasury rate using the
Black--Scholes model \citep{black1973pricing}. Both modes track ETFs
outside the trading universe and Alpaca's BTC/USD spot price as market
indicators.

\paragraph{Company information.}
Both modes provide company profiles, valuations, financial statements,
and corporate calendars. Paper-trading mode adds analyst, ownership,
insider, and estimate views. It draws on Polygon financial statements,
company data from Finnhub and Yahoo Finance, and earnings estimates
from Alpha Vantage. Backtest mode uses historical company profiles
and corporate actions from Polygon and earnings dates from Yahoo
Finance. Financial statements from Polygon and SEC EDGAR XBRL records
become visible on their public filing dates.

\paragraph{News and macroeconomic releases.}
Both modes merge and deduplicate news from Polygon, Finnhub, and Alpaca.
Paper-trading news includes source URLs. In backtest mode, agents see
articles only after publication. Daily Treasury yields and energy prices
come from Alpha Vantage in paper-trading mode and FRED in backtest mode.
The simulator uses the recorded release time when available and applies
a preset publication lag otherwise.

\subsection{Orders, Execution, and Account Updates}\label{execution-and-account-updates}

\paragraph{Order specification and submission.}
Stock and ETF orders accept a share quantity or dollar notional.
Available order types are market, limit, stop, stop-limit, and trailing
stop; bracket, one-triggers-other (OTO), and one-cancels-other (OCO)
links attach exits. Each option leg requires a separate order with an
integer contract count and an opening or closing intent. Submission
responses report acceptance or rejection and preview fees.

\paragraph{Execution mechanics across modes.}
In paper-trading mode, the broker enforces buying-power and short-sale
restrictions and processes working orders between decisions. In backtest
mode, the agent observes the close of the current one-minute bar at each
decision, and a new order first becomes eligible on a later bar with a
recorded trade in that instrument. Market orders fill at the next
eligible open; limit and stop orders fill only when a bar establishes
the price path, using the open on a gap through the trigger and the
limit or stop price otherwise. If a bar cannot establish the sequence,
the order waits. Each match fills the entire order quantity at traded
prices, without a separate spread, queue, volume-participation, or
market-impact model. Only regular-session bars are eligible, except for
stock and ETF limit orders that explicitly request extended-hours
execution.

\paragraph{Contingent exits and time-in-force.}
A bracket or OTO exit first becomes eligible on the bar after its
entry fills. An OCO exit cancels the other when it fills, and when
both are reachable within a bar the simulator takes the less
favorable price. Day orders expire at the session close;
good-till-cancelled orders and linked exits remain active until
filled, cancelled, or expired with the contract.

\paragraph{Buying-power and collateral checks.}
Before each fill, the simulator checks buying power at the execution
price using the cash and positions left by preceding fills. Equity
orders use the account's margin multiplier, long options require the
full premium, and short options require separate collateral. A
failed check leaves the position unchanged and returns a rejection.

\subsection{Transaction Costs and Fee Accounting}\label{transaction-cost-accounting}

\paragraph{Paper-trading mode.}
Fees posted to the paper accounts enter portfolio equity through the
broker's cash balance.\footnote{Alpaca describes intraday accrual and
end-of-day posting in its \href{https://docs.alpaca.markets/us/docs/regulatory-fees}{fee schedule}.
Its \href{https://docs.alpaca.markets/us/docs/paper-trading}{paper-trading
guide} lists regulatory fees among the effects excluded from simulation.
The study accounts recorded regulatory and option clearing fees.}

\paragraph{Backtest mode.}
The simulator uses Alpaca's commission-free schedule
(Table~\ref{tab:backtest_fees}). SEC fees and the FINRA trading
activity fee (TAF) apply to all sales, including short sales.
The Consolidated Audit Trail (CAT) fee applies to both purchases
and sales. Option trades also incur an options regulatory fee (ORF)
and an OCC clearing fee.
Fees accrue on fills and settle at the regular-session close.
Returns reflect the fees posted to each account. The simulator
charges no stock-borrow fees or margin interest. Short positions
incur a dividend debit on the ex-dividend date.

\begin{table}[H]
\centering
\begingroup
\small
\renewcommand{\arraystretch}{1.16}
\setlength{\tabcolsep}{3.5pt}
\begin{tabular*}{\linewidth}{@{\extracolsep{\fill}}llrr@{}}
\toprule
Fee & Side & Stocks/ETFs & Options \\
\midrule
SEC \S\,31 & Sell & 0.0000206 & 0.0000206 \\
FINRA TAF & Sell & 0.000195 & 0.00329 \\
\quad Cap per trade & & \$9.79 & None \\
CAT & Both & 0.000003 & 0.0003 \\
ORF & Both & -- & 0.015 \\
OCC clearing & Both & -- & 0.025 \\
\bottomrule
\end{tabular*}
\endgroup

\caption{Configured backtest fees in USD. SEC rates apply per dollar
of sale value, with a \(100\times\) multiplier on option premiums.
Other rates apply per share or contract.}
\label{tab:backtest_fees}
\end{table}

\section{Harness Details}\label{tool-and-skill-catalog}

\subsection{Tools and Skills}
Table~\ref{tab:tool_catalog} lists the tools and skills
available in each mode and the information each tool returns.

\begin{table*}[tp]
\centering
\scaledtable{1.0}{\begingroup%
\definecolor{ToolSubgroupInk}{HTML}{315B78}%
\definecolor{ToolSubgroupTint}{HTML}{EDF3F8}%
\begin{tabular}{@{}l>{\raggedright\arraybackslash}p{0.60\linewidth}cc@{}}%
\toprule
Tool / skill & Function and returned data & Paper & Backtest \\
\midrule
\multicolumn{4}{@{}c@{}}{\textbf{Core tools}} \\
\texttt{get\_universe} & Stock names and sectors; ETF names, tracking targets, leverage, and long/inverse/income direction & \ding{51} & \ding{51} \\
\texttt{get\_derivatives} & Underlying spot, option expiries, per-expiry strike ladders, calendar DTE, and related ETFs & \ding{51} & \ding{51} \\
\texttt{get\_bars} & Timestamped OHLCV bars; window open/close/range, price change, volume, and bar count; aggregation and partial-bar metadata & \ding{51} & \ding{51} \\
\texttt{get\_quote} & Last price, daily change, session-to-date OHLC, prior close, volume, approximate dollar turnover, turnover rate, and amplitude; trade time, session, and freshness; bid/ask, sizes, and spread when supplied & \ding{51} & \ding{51} \\
\texttt{get\_news} & Publication time, headline, summary, publisher/source, and symbols; company or macro scope with time and count filters & \ding{51} & \ding{51} \\
\texttt{get\_fundamentals} & Company profiles, valuation, financial statements, and corporate calendars & \ding{51} & \ding{51} \\
\texttt{get\_macro} & SPY/QQQ/DIA equity proxies; VIXY/UUP/USO/GLD/SLV and BTC prices and daily changes; $3\mathrm{M}$/$2\mathrm{Y}$/$10\mathrm{Y}$/$30\mathrm{Y}$ Treasury yields, basis-point moves, and $10\mathrm{Y}-2\mathrm{Y}$/$10\mathrm{Y}-3\mathrm{M}$ spreads; dated WTI, Brent, and natural-gas prices & \ding{51} & \ding{51} \\
\texttt{query\_options} & Contract identity, call/put, strike, expiry, calendar DTE, and moneyness; last trade, IV, and delta/gamma/theta/vega; trade time, age, and freshness; bid/ask, midpoint, and spread where supplied & \ding{51} & \ding{51} \\
\texttt{get\_account\_status} & Cash, NAV, buying power, gross/net exposure, session P\&L; marked positions and unrealized P\&L; working and terminal orders, fill quantities/prices/times, rejection reasons, triggers, linked exits, and fee schedule & \ding{51} & \ding{51} \\
\texttt{place\_equity\_order} & Submit stock or ETF orders, including linked orders & \ding{51} & \ding{51} \\
\texttt{place\_option\_order} & Submit single-leg option orders with position intent & \ding{51} & \ding{51} \\
\texttt{cancel\_order} & Cancel a working order by its identifier & \ding{51} & \ding{51} \\
\texttt{close\_position} & Submit an order to close all or part of a position & \ding{51} & \ding{51} \\
\texttt{web\_search} & Search results with titles, URLs, and snippets & \ding{51} & -- \\
\texttt{web\_fetch} & Readable page text, final URL, and truncation marker & \ding{51} & -- \\
\midrule
\multicolumn{4}{@{}c@{}}{\textbf{DayWeave extensions}} \\
\rowcolor{ToolSubgroupTint}
\multicolumn{4}{l}{\textcolor{ToolSubgroupInk}{\textbf{Tools}}} \\
\texttt{save\_memory} & Write recent notes, daily plans, and global memory & \ding{51} & \ding{51} \\
\texttt{load\_skill} & Load a selected trading or research playbook & \ding{51} & \ding{51} \\
\texttt{run\_bash} & Run shell or Python analysis in a persistent workspace & \ding{51} & \ding{51} \\
\texttt{estimate\_trade\_cost} & Preview configured fees for a proposed trade & \ding{51} & \ding{51} \\
\addlinespace
\rowcolor{ToolSubgroupTint}
\multicolumn{4}{l}{\textcolor{ToolSubgroupInk}{\textbf{Skills}}} \\
\texttt{advanced-orders} & Use bracket, OCO/OTO, trailing-stop, and exit orders & \ding{51} & \ding{51} \\
\texttt{options-strategies} & Build option strategies from single-leg orders & \ding{51} & \ding{51} \\
\texttt{trading-costs} & Review fees, trade sizing, and cost estimates & \ding{51} & \ding{51} \\
\texttt{fundamentals-deep-dive} & Explain detailed company and financial-data views & \ding{51} & -- \\
\bottomrule
\end{tabular}%
\endgroup%
}
\caption{Core tools and DayWeave extensions in paper-trading and backtest modes. OHLCV denotes open, high, low, close, and volume. DTE denotes days to expiry.}
\label{tab:tool_catalog}
\end{table*}

\subsection{Memory Lifecycle}\label{memory-across-decisions}

DayWeave attaches three memory layers to the observation of every window, differing in lifetime: recent notes cover the last five intraday windows, the daily plan covers one session, and cross-day experience persists across sessions. The agent writes all layers with \texttt{save\_memory}, and the current phase determines which layers it can write.

A session progresses through these memory layers across three phases. At the pre-market phase, the agent sees its cross-day experience and drafts a daily plan. During each intraday window, it sees the cross-day experience, the daily plan, and its recent notes. At the end of the window, the agent can leave one note for subsequent windows and update the daily plan. At the post-market phase, the agent receives the daily plan and recent notes and can revise the cross-day experience. When the next session begins, DayWeave archives and clears the daily plan and empties the note buffer, carrying over only the cross-day experience. Throughout this cycle, the daily plan may be updated in any phase, whereas the cross-day experience can be revised only during post-market review.

\section{Metric Definitions}\label{metrics-and-evaluation}

\paragraph{Daily returns and risk.}
Let \(E_0\) denote initial net equity and \(E_d\) denote net equity on trading day \(d\), including fees and open positions at market value.
Over \(D\) sessions, net return is \(R=E_D/E_0-1\).
For daily returns \(r_d=E_d/E_{d-1}-1\), let \(\bar r\) and \(s_r\) denote the sample mean and standard deviation.
Annualized volatility is \(\sqrt{252}\,s_r\).
Maximum drawdown includes the initial equity in the running peak,
\[
\mathrm{MDD}=\max_{1\le d\le D} \left(1-\frac{E_d}{\max_{0\le j\le d}E_j}\right).
\]
With a zero risk-free rate, the annualized Sharpe ratio is \(\sqrt{252}\,\bar r/s_r\).
Sortino uses a zero target and averages squared downside returns over all \(D\) sessions.
Calmar uses geometric annualized return.
\[
\begin{aligned}
\mathrm{Sortino} &= \frac{\sqrt{252}\,\bar r}{\sqrt{D^{-1}\sum_{d=1}^D \min(r_d,0)^2}},\\
\mathrm{Calmar} &= \frac{(E_D/E_0)^{252/D}-1}{\mathrm{MDD}}.
\end{aligned}
\]
A dash marks a ratio with a zero denominator.

\paragraph{Gross exposure.}
We define average gross exposure as the time-weighted average of the ratio of total absolute position value to net equity over regular trading hours, including periods spent entirely in cash.
Let \(\mathcal T\) denote the set of regular trading hours and \(|\mathcal T|\) its total duration.
Then
\[
\bar w=\frac{1}{|\mathcal T|}\int_{\mathcal T} \frac{\sum_i|q_i(u)p_i(u)m_i|}{E(u)}\,du ,
\]
where \(E(u)\) is net equity at time \(u\), and \(q_i(u)\), \(p_i(u)\), and \(m_i\) are the position quantity, mark price, and contract multiplier of instrument \(i\), respectively.
We value stocks and ETFs at market prices with \(m_i=1\), and options at their prevailing premiums with \(m_i=100\).
Positions and net equity reflect fees, dividends, splits, and option settlements.

In practice, we evaluate the integral using one-minute marks, further splitting paper-trading intervals at fill times to account for intraminute changes in positions.
For the resulting \(K\) valuation intervals, each of duration \(\Delta t_k\), we compute
\[
\bar w = \frac{1}{\sum_{k=1}^{K}\Delta t_k} \sum_{k=1}^{K}\Delta t_k \frac{\sum_i |q_i^{(k)}p_i^{(k)}m_i|}{E^{(k)}},
\]
where \(q_i^{(k)}\), \(p_i^{(k)}\), and \(E^{(k)}\) are the corresponding position quantities, mark prices, and net equity for interval \(k\).

\paragraph{Order count and win rate.}
Each distinct order ID with at least one fill counts once.
For win rate, we match offsetting fills in each instrument in first-in, first-out order, adjusting open lots for splits.
Each matched quantity is one closed fragment; we divide the number of fragments with positive pre-fee realized profit by the number with nonzero profit or loss.
Automatic option settlements update inventory at the strike where applicable and are excluded from order and fragment counts.

\section{Experimental Details}\label{evaluation-conventions}

\subsection{Model Identifiers}\label{model-identifiers}

Table~\ref{tab:model_ids} lists the identifier of each evaluated model.

\begin{table}[t]
\centering
\scaledtable{1.0}{\begin{tabular}{@{}lll@{}}
\toprule
Model & Identifier & Access \\
\midrule
\multicolumn{3}{@{}l}{\textbf{Prospective paper trading}} \\
DeepSeek-V4-Pro        & \texttt{DeepSeek-V4-Pro-0813}       & API   \\
GLM-5.3                & \texttt{glm-5.3}                    & API   \\
Hy4 preview            & \texttt{hy4-preview}                & API   \\
Kimi K3                & \texttt{kimi-k3}                    & API   \\
Qwen3.8-Max            & \texttt{qwen3.8-max-0902}           & API   \\
Gemini 3.7 Flash       & \texttt{gemini-3.7-flash}           & API   \\
GPT-6 Astra            & \texttt{gpt-6-astra}                & API   \\
Grok 4.6               & \texttt{grok-4.6}                   & API   \\
\midrule
\multicolumn{3}{@{}l}{\textbf{Long-term backtests and decision-frequency comparisons}} \\
Qwen3.5-397B-A17B      & \texttt{Qwen/Qwen3.5-397B-A17B}     & Local \\
GLM-5                  & \texttt{zai-org/GLM-5}              & Local \\
DeepSeek-V3.2          & \texttt{deepseek-ai/DeepSeek-V3.2}  & Local \\
Kimi K2.5              & \texttt{moonshotai/Kimi-K2.5}       & Local \\
MiniMax M2.5           & \texttt{MiniMaxAI/MiniMax-M2.5}     & Local \\
GPT-5.2                & \texttt{gpt-5.2-2025-12-11}         & API   \\
Claude Opus 4.6        & \texttt{claude-opus-4-6}            & API   \\
Gemini 3.1 Pro Preview & \texttt{gemini-3.1-pro-preview}     & API   \\
Seed2.0 Pro            & \texttt{doubao-seed-2-0-pro-260215} & API   \\
\bottomrule
\end{tabular}
}
\caption{Model identifiers. API models are called through LiteLLM with the listed identifiers; local models are listed by their Hugging Face repositories.}
\label{tab:model_ids}
\end{table}

\begin{figure*}[!t]
\centering
\includegraphics[width=0.90\textwidth]{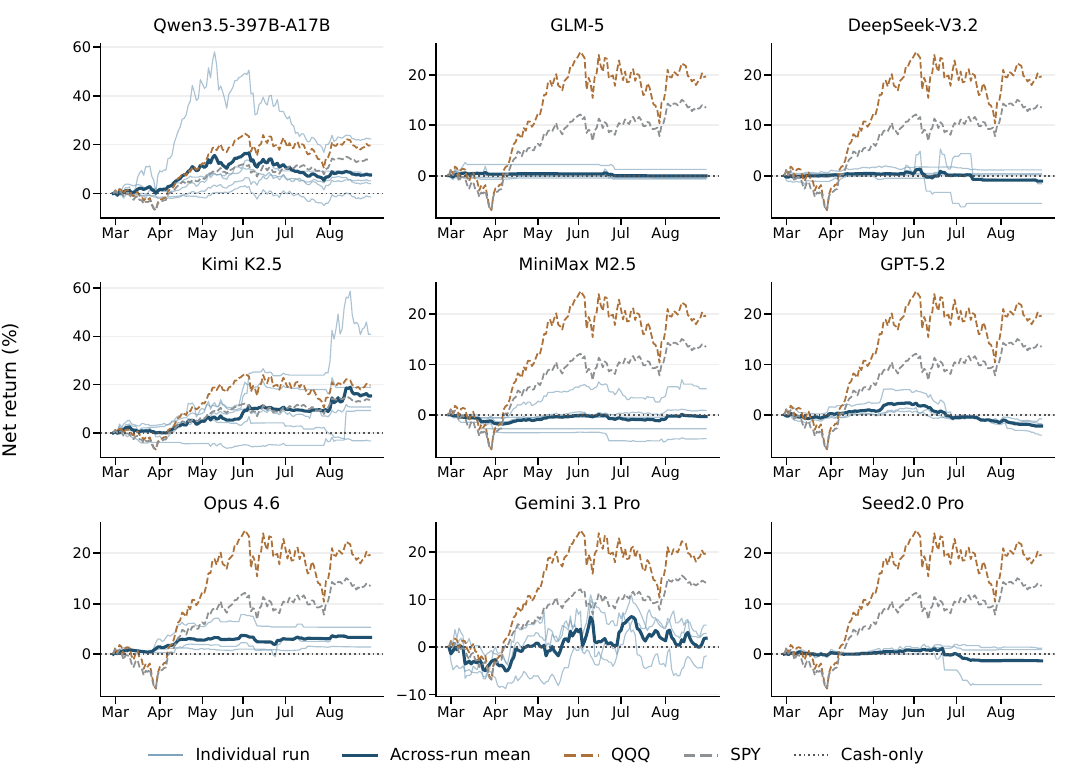}
\caption{Daily cumulative returns in the long-term backtests (\(20\)-minute interval). Thin curves show individual runs and thick curves their daily means. Each panel has its own vertical scale.}
\label{fig:backtest_equity}
\end{figure*}

\subsection{Consistency Across Runs}\label{sec:consistency-details}

For the long-term backtests, we estimate a
one-way intraclass correlation for each metric in
Table~\ref{tab:repeated_behavior}.
Let \(\mathrm{MS}_B\) and \(\mathrm{MS}_W\) denote the between-model
and within-model mean squares. For \(M \) models, \(n_m\) runs of
model \(m\), and \(N=\sum_m n_m\), the estimate is
\[
\mathrm{ICC}=\frac{\mathrm{MS}_B-\mathrm{MS}_W}
{\mathrm{MS}_B+(k_0-1)\,\mathrm{MS}_W},
\]
where \(k_0=(N-\sum_m n_m^2/N)/(M-1)\) adjusts for unequal
run counts.

As a check that is less sensitive to extreme runs, we replace each metric's values by their ranks across all runs and apply the same estimator.
Under ranks, style metrics remain the most model-specific and outcomes the least, with risk metrics in between (Table~\ref{tab:repeated_behavior_rank}).

\begin{table}[t]
\centering
\scaledtable{1.0}{
\begingroup
\setlength{\tabcolsep}{3pt}
\renewcommand{\arraystretch}{1.1}
\scalebox{0.85}{
\begin{tabular}{@{}l|ccc|cc|cccc@{}}
\toprule
 &
\multicolumn{3}{c|}{\textbf{Style}} &
\multicolumn{2}{c|}{\textbf{Risk}} &
\multicolumn{4}{c}{\textbf{Outcome}} \\
 & Orders & Stk. Share & Exp. & Vol. & MDD & Sortino & Sharpe & Return & Win \\
\midrule
ICC & $0.79$ & $0.58$ & $0.50$ & $0.58$ & $0.34$ & $0.40$ & $0.29$ & $0.29$ & $0.10$ \\
Rank ICC & $0.73$ & $0.69$ & $0.67$ & $0.65$ & $0.45$ & $0.39$ & $0.37$ & $0.26$ & $0.14$ \\
\bottomrule
\end{tabular}
}
\endgroup
}
\caption{ICC on raw values and on ranks across long-term backtest runs.}
\label{tab:repeated_behavior_rank}
\end{table}

Across runs, volatility correlates with gross exposure (Spearman
\(\rho=0.79\)) and with MDD (\(\rho=0.93\)). Scaling each run's MDD
by its volatility gives an ICC of only \(0.13\), indicating that
drawdown depth varies across runs even relative to the volatility
of the account.

\subsection{Per-Run Backtest Results}\label{individual-backtest-results}

Fig.~\ref{fig:backtest_equity} shows daily cumulative returns for all runs of the long-term backtests and the mean trajectory for each model.
Tables~\ref{tab:repeat_qwen}--\ref{tab:repeat_seed} report all individual runs from the long-term backtests (\(20\)-minute interval) and decision-frequency comparisons (one-hour, two-hour, and daily intervals). For each model and decision interval, rows \texttt{R1}, \texttt{R2}, and onward denote individual runs, while \texttt{Avg.} reports their mean and sample standard deviation.

\begin{table*}[p]
\centering
\begin{minipage}{\linewidth}
\centering
\scaledtable[0.43\textheight]{1.0}{\begingroup
\definecolor{GroupTint}{RGB}{240,241,243}%
\newcommand{\statvalue}[1]{#1}
\newcommand{\meanstd}[2]{\(\vcenter{\hbox{\shortstack[c]{#1\\{\scriptsize\color[gray]{0.4}$\pm\,\mathsd{#2}$}}}}\)}
\begin{tabular}{@{}lcccccccccc@{}}
\toprule
Interval & Run & Return (\%) & Vol. (\%) & MDD (\%) & Sharpe & Sortino & Calmar & Win (\%) & Exp. (\%) & Orders \\
\midrule
\multirow{6}{*}{20 min} & R1 & \statvalue{$-1.42$} & \statvalue{$11.37$} & \statvalue{$7.85$} & \statvalue{$-0.19$} & \statvalue{$-0.27$} & \statvalue{$-0.36$} & \statvalue{$57.75$} & \statvalue{$78.21$} & \statvalue{$189$} \\
 & R2 & \statvalue{$7.70$} & \statvalue{$12.01$} & \statvalue{$5.80$} & \statvalue{$1.29$} & \statvalue{$2.01$} & \statvalue{$2.73$} & \statvalue{$37.18$} & \statvalue{$16.80$} & \statvalue{$134$} \\
 & R3 & \statvalue{$5.17$} & \statvalue{$7.13$} & \statvalue{$5.62$} & \statvalue{$1.44$} & \statvalue{$2.28$} & \statvalue{$1.87$} & \statvalue{$49.06$} & \statvalue{$9.83$} & \statvalue{$97$} \\
 & R4 & \statvalue{$22.34$} & \statvalue{$35.20$} & \statvalue{$26.04$} & \statvalue{$1.31$} & \statvalue{$1.94$} & \statvalue{$1.89$} & \statvalue{$56.38$} & \statvalue{$59.01$} & \statvalue{$667$} \\
 & R5 & \statvalue{$4.03$} & \statvalue{$10.79$} & \statvalue{$5.88$} & \statvalue{$0.78$} & \statvalue{$1.11$} & \statvalue{$1.39$} & \statvalue{$44.00$} & \statvalue{$30.37$} & \statvalue{$42$} \\
\cmidrule(l){2-11}
 & \textbf{Avg.} & \meanstd{$\mathbf{7.56}$}{8.91} & \meanstd{$\mathbf{15.30}$}{11.29} & \meanstd{$\mathbf{10.24}$}{8.88} & \meanstd{$\mathbf{0.92}$}{0.67} & \meanstd{$\mathbf{1.41}$}{1.04} & \meanstd{$\mathbf{1.51}$}{1.15} & \meanstd{$\mathbf{48.87}$}{8.60} & \meanstd{$\mathbf{38.84}$}{28.97} & \meanstd{$\mathbf{225.8}$}{252.4} \\
\midrule
\multirow{6}{*}{1 h} & R1 & \statvalue{$4.37$} & \statvalue{$3.84$} & \statvalue{$1.69$} & \statvalue{$2.23$} & \statvalue{$3.32$} & \statvalue{$5.23$} & \statvalue{$75.86$} & \statvalue{$3.78$} & \statvalue{$150$} \\
 & R2 & \statvalue{$46.26$} & \statvalue{$27.70$} & \statvalue{$9.83$} & \statvalue{$2.86$} & \statvalue{$5.16$} & \statvalue{$11.46$} & \statvalue{$77.78$} & \statvalue{$30.64$} & \statvalue{$22$} \\
 & R3 & \statvalue{$9.92$} & \statvalue{$12.85$} & \statvalue{$6.17$} & \statvalue{$1.53$} & \statvalue{$2.07$} & \statvalue{$3.34$} & \statvalue{$85.11$} & \statvalue{$37.26$} & \statvalue{$56$} \\
 & R4 & \statvalue{$76.69$} & \statvalue{$51.12$} & \statvalue{$9.75$} & \statvalue{$2.43$} & \statvalue{$10.77$} & \statvalue{$21.47$} & \statvalue{$61.45$} & \statvalue{$2.11$} & \statvalue{$145$} \\
 & R5 & \statvalue{$8.91$} & \statvalue{$25.70$} & \statvalue{$12.35$} & \statvalue{$0.79$} & \statvalue{$1.20$} & \statvalue{$1.50$} & \statvalue{$56.12$} & \statvalue{$30.59$} & \statvalue{$138$} \\
\cmidrule(l){2-11}
 & \textbf{Avg.} & \meanstd{$\mathbf{29.23}$}{31.41} & \meanstd{$\mathbf{24.24}$}{17.91} & \meanstd{$\mathbf{7.96}$}{4.14} & \meanstd{$\mathbf{1.97}$}{0.82} & \meanstd{$\mathbf{4.50}$}{3.81} & \meanstd{$\mathbf{8.60}$}{8.11} & \meanstd{$\mathbf{71.26}$}{12.05} & \meanstd{$\mathbf{20.88}$}{16.60} & \meanstd{$\mathbf{102.2}$}{59.1} \\
\midrule
\multirow{6}{*}{2 h} & R1 & \statvalue{$-1.46$} & \statvalue{$7.84$} & \statvalue{$4.07$} & \statvalue{$-0.33$} & \statvalue{$-0.41$} & \statvalue{$-0.71$} & \statvalue{$38.46$} & \statvalue{$7.11$} & \statvalue{$20$} \\
 & R2 & \statvalue{$7.64$} & \statvalue{$13.39$} & \statvalue{$5.41$} & \statvalue{$1.16$} & \statvalue{$2.03$} & \statvalue{$2.91$} & \statvalue{$53.49$} & \statvalue{$14.30$} & \statvalue{$80$} \\
 & R3 & \statvalue{$13.91$} & \statvalue{$10.38$} & \statvalue{$3.87$} & \statvalue{$2.54$} & \statvalue{$4.40$} & \statvalue{$7.63$} & \statvalue{$45.71$} & \statvalue{$13.63$} & \statvalue{$41$} \\
 & R4 & \statvalue{$15.75$} & \statvalue{$14.50$} & \statvalue{$6.54$} & \statvalue{$2.07$} & \statvalue{$3.27$} & \statvalue{$5.15$} & \statvalue{$67.44$} & \statvalue{$13.65$} & \statvalue{$62$} \\
 & R5 & \statvalue{$5.59$} & \statvalue{$5.25$} & \statvalue{$1.47$} & \statvalue{$2.08$} & \statvalue{$4.10$} & \statvalue{$7.77$} & \statvalue{$80.56$} & \statvalue{$4.51$} & \statvalue{$37$} \\
\cmidrule(l){2-11}
 & \textbf{Avg.} & \meanstd{$\mathbf{8.28}$}{6.89} & \meanstd{$\mathbf{10.27}$}{3.83} & \meanstd{$\mathbf{4.27}$}{1.90} & \meanstd{$\mathbf{1.50}$}{1.14} & \meanstd{$\mathbf{2.68}$}{1.95} & \meanstd{$\mathbf{4.55}$}{3.55} & \meanstd{$\mathbf{57.13}$}{16.94} & \meanstd{$\mathbf{10.64}$}{4.51} & \meanstd{$\mathbf{48.0}$}{23.3} \\
\midrule
\multirow{6}{*}{1 d} & R1 & \statvalue{$2.35$} & \statvalue{$4.07$} & \statvalue{$1.38$} & \statvalue{$1.15$} & \statvalue{$1.72$} & \statvalue{$3.42$} & \statvalue{$40.00$} & \statvalue{$3.33$} & \statvalue{$20$} \\
 & R2 & \statvalue{$22.13$} & \statvalue{$10.08$} & \statvalue{$2.25$} & \statvalue{$3.99$} & \statvalue{$7.14$} & \statvalue{$21.61$} & \statvalue{$77.78$} & \statvalue{$26.88$} & \statvalue{$19$} \\
 & R3 & \statvalue{$2.96$} & \statvalue{$10.25$} & \statvalue{$6.97$} & \statvalue{$0.62$} & \statvalue{$0.85$} & \statvalue{$0.85$} & \statvalue{$100.00$} & \statvalue{$14.69$} & \statvalue{$6$} \\
 & R4 & \statvalue{$29.49$} & \statvalue{$28.96$} & \statvalue{$18.36$} & \statvalue{$1.92$} & \statvalue{$2.96$} & \statvalue{$3.65$} & \statvalue{$90.00$} & \statvalue{$44.71$} & \statvalue{$14$} \\
 & R5 & \statvalue{$-1.21$} & \statvalue{$0.97$} & \statvalue{$1.21$} & \statvalue{$-2.48$} & \statvalue{$-2.74$} & \statvalue{$-1.97$} & \statvalue{$0.00$} & \statvalue{$0.83$} & \statvalue{$6$} \\
\cmidrule(l){2-11}
 & \textbf{Avg.} & \meanstd{$\mathbf{11.14}$}{13.73} & \meanstd{$\mathbf{10.87}$}{10.87} & \meanstd{$\mathbf{6.03}$}{7.28} & \meanstd{$\mathbf{1.04}$}{2.35} & \meanstd{$\mathbf{1.99}$}{3.57} & \meanstd{$\mathbf{5.51}$}{9.28} & \meanstd{$\mathbf{61.56}$}{41.24} & \meanstd{$\mathbf{18.09}$}{18.12} & \meanstd{$\mathbf{13.0}$}{6.8} \\
\bottomrule
\end{tabular}
\endgroup
}
\captionof{table}{Qwen3.5-397B-A17B across four decision intervals (five runs per interval).}
\label{tab:repeat_qwen}
\end{minipage}\par\bigskip
\begin{minipage}{\linewidth}
\centering
\scaledtable[0.43\textheight]{1.0}{\begingroup
\definecolor{GroupTint}{RGB}{240,241,243}%
\newcommand{\statvalue}[1]{#1}
\newcommand{\meanstd}[2]{\(\vcenter{\hbox{\shortstack[c]{#1\\{\scriptsize\color[gray]{0.4}$\pm\,\mathsd{#2}$}}}}\)}
\begin{tabular}{@{}lcccccccccc@{}}
\toprule
Interval & Run & Return (\%) & Vol. (\%) & MDD (\%) & Sharpe & Sortino & Calmar & Win (\%) & Exp. (\%) & Orders \\
\midrule
\multirow{6}{*}{20 min} & R1 & \statvalue{$-0.45$} & \statvalue{$1.71$} & \statvalue{$0.82$} & \statvalue{$-0.51$} & \statvalue{$-0.85$} & \statvalue{$-1.09$} & \statvalue{$28.57$} & \statvalue{$0.42$} & \statvalue{$13$} \\
 & R2 & \statvalue{$-0.47$} & \statvalue{$0.72$} & \statvalue{$0.71$} & \statvalue{$-1.30$} & \statvalue{$-1.40$} & \statvalue{$-1.32$} & \statvalue{$36.36$} & \statvalue{$0.33$} & \statvalue{$36$} \\
 & R3 & \statvalue{$-0.67$} & \statvalue{$4.46$} & \statvalue{$2.48$} & \statvalue{$-0.28$} & \statvalue{$-0.39$} & \statvalue{$-0.53$} & \statvalue{$25.00$} & \statvalue{$5.19$} & \statvalue{$8$} \\
 & R4 & \statvalue{$1.25$} & \statvalue{$2.15$} & \statvalue{$1.32$} & \statvalue{$1.16$} & \statvalue{$1.96$} & \statvalue{$1.90$} & \statvalue{$71.43$} & \statvalue{$1.12$} & \statvalue{$11$} \\
 & R5 & \statvalue{$0.07$} & \statvalue{$0.94$} & \statvalue{$0.57$} & \statvalue{$0.16$} & \statvalue{$0.23$} & \statvalue{$0.26$} & \statvalue{$41.67$} & \statvalue{$0.83$} & \statvalue{$20$} \\
\cmidrule(l){2-11}
 & \textbf{Avg.} & \meanstd{$\mathbf{-0.05}$}{0.78} & \meanstd{$\mathbf{2.00}$}{1.49} & \meanstd{$\mathbf{1.18}$}{0.78} & \meanstd{$\mathbf{-0.15}$}{0.91} & \meanstd{$\mathbf{-0.09}$}{1.29} & \meanstd{$\mathbf{-0.16}$}{1.30} & \meanstd{$\mathbf{40.61}$}{18.42} & \meanstd{$\mathbf{1.58}$}{2.04} & \meanstd{$\mathbf{17.6}$}{11.2} \\
\midrule
\multirow{6}{*}{1 h} & R1 & \statvalue{$0.69$} & \statvalue{$3.14$} & \statvalue{$2.50$} & \statvalue{$0.45$} & \statvalue{$0.86$} & \statvalue{$0.55$} & \statvalue{$50.00$} & \statvalue{$2.04$} & \statvalue{$27$} \\
 & R2 & \statvalue{$-0.19$} & \statvalue{$0.67$} & \statvalue{$0.45$} & \statvalue{$-0.56$} & \statvalue{$-0.79$} & \statvalue{$-0.85$} & \statvalue{$33.33$} & \statvalue{$0.36$} & \statvalue{$5$} \\
 & R3 & \statvalue{$-6.76$} & \statvalue{$6.61$} & \statvalue{$7.97$} & \statvalue{$-2.07$} & \statvalue{$-2.20$} & \statvalue{$-1.63$} & \statvalue{$50.00$} & \statvalue{$4.88$} & \statvalue{$61$} \\
 & R4 & \statvalue{$0.03$} & \statvalue{$0.30$} & \statvalue{$0.12$} & \statvalue{$0.17$} & \statvalue{$0.30$} & \statvalue{$0.45$} & \statvalue{$100.00$} & \statvalue{$0.07$} & \statvalue{$5$} \\
 & R5 & \statvalue{$-0.87$} & \statvalue{$0.99$} & \statvalue{$0.95$} & \statvalue{$-1.75$} & \statvalue{$-1.76$} & \statvalue{$-1.80$} & \statvalue{$0.00$} & \statvalue{$0.12$} & \statvalue{$7$} \\
\cmidrule(l){2-11}
 & \textbf{Avg.} & \meanstd{$\mathbf{-1.42}$}{3.04} & \meanstd{$\mathbf{2.34}$}{2.63} & \meanstd{$\mathbf{2.40}$}{3.25} & \meanstd{$\mathbf{-0.75}$}{1.13} & \meanstd{$\mathbf{-0.72}$}{1.30} & \meanstd{$\mathbf{-0.65}$}{1.12} & \meanstd{$\mathbf{46.67}$}{36.13} & \meanstd{$\mathbf{1.49}$}{2.06} & \meanstd{$\mathbf{21.0}$}{24.2} \\
\midrule
\multirow{6}{*}{2 h} & R1 & \statvalue{$-0.35$} & \statvalue{$0.59$} & \statvalue{$0.41$} & \statvalue{$-1.19$} & \statvalue{$-1.21$} & \statvalue{$-1.70$} & \statvalue{$66.67$} & \statvalue{$0.05$} & \statvalue{$5$} \\
 & R2 & \statvalue{$0.99$} & \statvalue{$6.40$} & \statvalue{$4.95$} & \statvalue{$0.34$} & \statvalue{$0.53$} & \statvalue{$0.40$} & \statvalue{$81.25$} & \statvalue{$5.10$} & \statvalue{$24$} \\
 & R3 & \statvalue{$1.23$} & \statvalue{$2.06$} & \statvalue{$0.66$} & \statvalue{$1.19$} & \statvalue{$2.15$} & \statvalue{$3.71$} & \statvalue{$43.75$} & \statvalue{$1.13$} & \statvalue{$29$} \\
 & R4 & \statvalue{$11.16$} & \statvalue{$15.23$} & \statvalue{$4.53$} & \statvalue{$1.45$} & \statvalue{$2.96$} & \statvalue{$5.16$} & \statvalue{$40.00$} & \statvalue{$7.94$} & \statvalue{$9$} \\
 & R5 & \statvalue{$0.68$} & \statvalue{$1.43$} & \statvalue{$0.77$} & \statvalue{$0.95$} & \statvalue{$1.93$} & \statvalue{$1.77$} & \statvalue{$72.73$} & \statvalue{$3.75$} & \statvalue{$17$} \\
\cmidrule(l){2-11}
 & \textbf{Avg.} & \meanstd{$\mathbf{2.74}$}{4.74} & \meanstd{$\mathbf{5.14}$}{6.07} & \meanstd{$\mathbf{2.27}$}{2.27} & \meanstd{$\mathbf{0.55}$}{1.06} & \meanstd{$\mathbf{1.27}$}{1.64} & \meanstd{$\mathbf{1.87}$}{2.70} & \meanstd{$\mathbf{60.88}$}{18.15} & \meanstd{$\mathbf{3.59}$}{3.16} & \meanstd{$\mathbf{16.8}$}{10.0} \\
\midrule
\multirow{6}{*}{1 d} & R1 & \statvalue{$2.89$} & \statvalue{$4.79$} & \statvalue{$2.28$} & \statvalue{$1.21$} & \statvalue{$2.41$} & \statvalue{$2.56$} & \statvalue{$50.00$} & \statvalue{$4.10$} & \statvalue{$13$} \\
 & R2 & \statvalue{$2.78$} & \statvalue{$5.38$} & \statvalue{$2.20$} & \statvalue{$1.04$} & \statvalue{$1.97$} & \statvalue{$2.54$} & \statvalue{$50.00$} & \statvalue{$4.28$} & \statvalue{$17$} \\
 & R3 & \statvalue{$0.82$} & \statvalue{$3.41$} & \statvalue{$1.47$} & \statvalue{$0.49$} & \statvalue{$0.68$} & \statvalue{$1.11$} & \statvalue{$40.00$} & \statvalue{$2.95$} & \statvalue{$9$} \\
 & R4 & \statvalue{$-2.37$} & \statvalue{$5.31$} & \statvalue{$2.98$} & \statvalue{$-0.87$} & \statvalue{$-1.06$} & \statvalue{$-1.56$} & \statvalue{$33.33$} & \statvalue{$3.47$} & \statvalue{$17$} \\
 & R5 & \statvalue{$-1.63$} & \statvalue{$2.15$} & \statvalue{$1.93$} & \statvalue{$-1.50$} & \statvalue{$-1.64$} & \statvalue{$-1.66$} & \statvalue{$0.00$} & \statvalue{$0.88$} & \statvalue{$3$} \\
\cmidrule(l){2-11}
 & \textbf{Avg.} & \meanstd{$\mathbf{0.50}$}{2.44} & \meanstd{$\mathbf{4.21}$}{1.40} & \meanstd{$\mathbf{2.17}$}{0.55} & \meanstd{$\mathbf{0.07}$}{1.20} & \meanstd{$\mathbf{0.47}$}{1.79} & \meanstd{$\mathbf{0.60}$}{2.10} & \meanstd{$\mathbf{34.67}$}{20.63} & \meanstd{$\mathbf{3.13}$}{1.37} & \meanstd{$\mathbf{11.8}$}{5.9} \\
\bottomrule
\end{tabular}
\endgroup
}
\captionof{table}{GLM-5 across four decision intervals (five runs per interval).}
\label{tab:repeat_glm}
\end{minipage}
\end{table*}

\begin{table*}[p]
\centering
\begin{minipage}{\linewidth}
\centering
\scaledtable[0.43\textheight]{1.0}{\begingroup
\definecolor{GroupTint}{RGB}{240,241,243}%
\newcommand{\statvalue}[1]{#1}
\newcommand{\meanstd}[2]{\(\vcenter{\hbox{\shortstack[c]{#1\\{\scriptsize\color[gray]{0.4}$\pm\,\mathsd{#2}$}}}}\)}
\begin{tabular}{@{}lcccccccccc@{}}
\toprule
Interval & Run & Return (\%) & Vol. (\%) & MDD (\%) & Sharpe & Sortino & Calmar & Win (\%) & Exp. (\%) & Orders \\
\midrule
\multirow{6}{*}{20 min} & R1 & \statvalue{$0.39$} & \statvalue{$1.29$} & \statvalue{$0.48$} & \statvalue{$0.60$} & \statvalue{$1.59$} & \statvalue{$1.61$} & \statvalue{$52.99$} & \statvalue{$0.18$} & \statvalue{$225$} \\
 & R2 & \statvalue{$0.17$} & \statvalue{$0.46$} & \statvalue{$0.16$} & \statvalue{$0.75$} & \statvalue{$1.56$} & \statvalue{$2.13$} & \statvalue{$47.69$} & \statvalue{$0.23$} & \statvalue{$125$} \\
 & R3 & \statvalue{$-1.60$} & \statvalue{$10.22$} & \statvalue{$6.55$} & \statvalue{$-0.26$} & \statvalue{$-0.39$} & \statvalue{$-0.48$} & \statvalue{$45.59$} & \statvalue{$1.49$} & \statvalue{$136$} \\
 & R4 & \statvalue{$-5.50$} & \statvalue{$10.14$} & \statvalue{$10.56$} & \statvalue{$-1.06$} & \statvalue{$-1.30$} & \statvalue{$-1.01$} & \statvalue{$35.71$} & \statvalue{$2.74$} & \statvalue{$202$} \\
 & R5 & \statvalue{$1.14$} & \statvalue{$2.45$} & \statvalue{$0.90$} & \statvalue{$0.93$} & \statvalue{$1.51$} & \statvalue{$2.53$} & \statvalue{$41.59$} & \statvalue{$1.34$} & \statvalue{$415$} \\
\cmidrule(l){2-11}
 & \textbf{Avg.} & \meanstd{$\mathbf{-1.08}$}{2.67} & \meanstd{$\mathbf{4.91}$}{4.86} & \meanstd{$\mathbf{3.73}$}{4.63} & \meanstd{$\mathbf{0.19}$}{0.84} & \meanstd{$\mathbf{0.59}$}{1.35} & \meanstd{$\mathbf{0.96}$}{1.60} & \meanstd{$\mathbf{44.72}$}{6.50} & \meanstd{$\mathbf{1.20}$}{1.06} & \meanstd{$\mathbf{220.6}$}{116.7} \\
\midrule
\multirow{6}{*}{1 h} & R1 & \statvalue{$-1.21$} & \statvalue{$1.57$} & \statvalue{$1.41$} & \statvalue{$-1.53$} & \statvalue{$-1.73$} & \statvalue{$-1.70$} & \statvalue{$33.33$} & \statvalue{$0.46$} & \statvalue{$140$} \\
 & R2 & \statvalue{$0.53$} & \statvalue{$1.74$} & \statvalue{$1.00$} & \statvalue{$0.61$} & \statvalue{$0.84$} & \statvalue{$1.05$} & \statvalue{$40.24$} & \statvalue{$2.12$} & \statvalue{$310$} \\
 & R3 & \statvalue{$5.15$} & \statvalue{$8.38$} & \statvalue{$2.61$} & \statvalue{$1.23$} & \statvalue{$2.64$} & \statvalue{$4.01$} & \statvalue{$52.50$} & \statvalue{$1.23$} & \statvalue{$79$} \\
 & R4 & \statvalue{$-6.66$} & \statvalue{$4.56$} & \statvalue{$7.54$} & \statvalue{$-2.97$} & \statvalue{$-3.02$} & \statvalue{$-1.70$} & \statvalue{$39.13$} & \statvalue{$0.55$} & \statvalue{$87$} \\
 & R5 & \statvalue{$3.19$} & \statvalue{$7.95$} & \statvalue{$3.31$} & \statvalue{$0.82$} & \statvalue{$1.14$} & \statvalue{$1.95$} & \statvalue{$39.43$} & \statvalue{$8.13$} & \statvalue{$551$} \\
\cmidrule(l){2-11}
 & \textbf{Avg.} & \meanstd{$\mathbf{0.20}$}{4.55} & \meanstd{$\mathbf{4.84}$}{3.26} & \meanstd{$\mathbf{3.17}$}{2.61} & \meanstd{$\mathbf{-0.37}$}{1.81} & \meanstd{$\mathbf{-0.02}$}{2.30} & \meanstd{$\mathbf{0.72}$}{2.46} & \meanstd{$\mathbf{40.93}$}{7.03} & \meanstd{$\mathbf{2.50}$}{3.22} & \meanstd{$\mathbf{233.4}$}{200.5} \\
\midrule
\multirow{6}{*}{2 h} & R1 & \statvalue{$-4.16$} & \statvalue{$6.60$} & \statvalue{$5.88$} & \statvalue{$-1.25$} & \statvalue{$-1.41$} & \statvalue{$-1.38$} & \statvalue{$43.90$} & \statvalue{$3.16$} & \statvalue{$102$} \\
 & R2 & \statvalue{$1.03$} & \statvalue{$14.54$} & \statvalue{$10.10$} & \statvalue{$0.21$} & \statvalue{$0.31$} & \statvalue{$0.20$} & \statvalue{$43.18$} & \statvalue{$9.05$} & \statvalue{$87$} \\
 & R3 & \statvalue{$-0.79$} & \statvalue{$1.48$} & \statvalue{$0.85$} & \statvalue{$-1.05$} & \statvalue{$-1.48$} & \statvalue{$-1.83$} & \statvalue{$52.00$} & \statvalue{$0.24$} & \statvalue{$97$} \\
 & R4 & \statvalue{$-0.56$} & \statvalue{$1.48$} & \statvalue{$1.44$} & \statvalue{$-0.74$} & \statvalue{$-0.93$} & \statvalue{$-0.76$} & \statvalue{$47.33$} & \statvalue{$1.62$} & \statvalue{$208$} \\
 & R5 & \statvalue{$0.14$} & \statvalue{$1.59$} & \statvalue{$0.52$} & \statvalue{$0.18$} & \statvalue{$0.52$} & \statvalue{$0.52$} & \statvalue{$52.43$} & \statvalue{$0.62$} & \statvalue{$322$} \\
\cmidrule(l){2-11}
 & \textbf{Avg.} & \meanstd{$\mathbf{-0.87}$}{1.97} & \meanstd{$\mathbf{5.14}$}{5.70} & \meanstd{$\mathbf{3.76}$}{4.15} & \meanstd{$\mathbf{-0.53}$}{0.69} & \meanstd{$\mathbf{-0.60}$}{0.95} & \meanstd{$\mathbf{-0.65}$}{1.00} & \meanstd{$\mathbf{47.77}$}{4.35} & \meanstd{$\mathbf{2.94}$}{3.60} & \meanstd{$\mathbf{163.2}$}{101.4} \\
\midrule
\multirow{6}{*}{1 d} & R1 & \statvalue{$-0.08$} & \statvalue{$0.11$} & \statvalue{$0.08$} & \statvalue{$-1.41$} & \statvalue{$-1.41$} & \statvalue{$-1.98$} & \statvalue{$0.00$} & \statvalue{$0.00$} & \statvalue{$4$} \\
 & R2 & \statvalue{$-8.01$} & \statvalue{$8.32$} & \statvalue{$10.15$} & \statvalue{$-1.95$} & \statvalue{$-2.33$} & \statvalue{$-1.50$} & \statvalue{$30.00$} & \statvalue{$7.30$} & \statvalue{$40$} \\
 & R3 & \statvalue{$-0.07$} & \statvalue{$0.17$} & \statvalue{$0.15$} & \statvalue{$-0.79$} & \statvalue{$-0.99$} & \statvalue{$-0.90$} & \statvalue{$47.37$} & \statvalue{$0.12$} & \statvalue{$37$} \\
 & R4 & \statvalue{$-1.29$} & \statvalue{$1.35$} & \statvalue{$1.49$} & \statvalue{$-1.91$} & \statvalue{$-1.92$} & \statvalue{$-1.72$} & \statvalue{$45.45$} & \statvalue{$0.06$} & \statvalue{$44$} \\
 & R5 & \statvalue{$-0.28$} & \statvalue{$0.38$} & \statvalue{$0.36$} & \statvalue{$-1.47$} & \statvalue{$-1.54$} & \statvalue{$-1.56$} & \statvalue{$0.00$} & \statvalue{$0.06$} & \statvalue{$4$} \\
\cmidrule(l){2-11}
 & \textbf{Avg.} & \meanstd{$\mathbf{-1.95}$}{3.43} & \meanstd{$\mathbf{2.06}$}{3.53} & \meanstd{$\mathbf{2.45}$}{4.35} & \meanstd{$\mathbf{-1.51}$}{0.47} & \meanstd{$\mathbf{-1.64}$}{0.51} & \meanstd{$\mathbf{-1.53}$}{0.40} & \meanstd{$\mathbf{24.56}$}{23.41} & \meanstd{$\mathbf{1.51}$}{3.24} & \meanstd{$\mathbf{25.8}$}{20.1} \\
\bottomrule
\end{tabular}
\endgroup
}
\captionof{table}{DeepSeek-V3.2 across four decision intervals (five runs per interval).}
\label{tab:repeat_deepseek}
\end{minipage}\par\bigskip
\begin{minipage}{\linewidth}
\centering
\scaledtable[0.43\textheight]{1.0}{\begingroup
\definecolor{GroupTint}{RGB}{240,241,243}%
\newcommand{\statvalue}[1]{#1}
\newcommand{\meanstd}[2]{\(\vcenter{\hbox{\shortstack[c]{#1\\{\scriptsize\color[gray]{0.4}$\pm\,\mathsd{#2}$}}}}\)}
\begin{tabular}{@{}lcccccccccc@{}}
\toprule
Interval & Run & Return (\%) & Vol. (\%) & MDD (\%) & Sharpe & Sortino & Calmar & Win (\%) & Exp. (\%) & Orders \\
\midrule
\multirow{6}{*}{20 min} & R1 & \statvalue{$10.74$} & \statvalue{$9.69$} & \statvalue{$3.59$} & \statvalue{$2.14$} & \statvalue{$3.64$} & \statvalue{$6.25$} & \statvalue{$60.44$} & \statvalue{$27.03$} & \statvalue{$108$} \\
 & R2 & \statvalue{$-3.32$} & \statvalue{$13.10$} & \statvalue{$9.45$} & \statvalue{$-0.45$} & \statvalue{$-0.66$} & \statvalue{$-0.69$} & \statvalue{$43.56$} & \statvalue{$14.65$} & \statvalue{$159$} \\
 & R3 & \statvalue{$40.96$} & \statvalue{$28.31$} & \statvalue{$11.36$} & \statvalue{$2.55$} & \statvalue{$4.81$} & \statvalue{$8.59$} & \statvalue{$59.13$} & \statvalue{$16.63$} & \statvalue{$181$} \\
 & R4 & \statvalue{$9.29$} & \statvalue{$19.38$} & \statvalue{$7.29$} & \statvalue{$1.00$} & \statvalue{$3.25$} & \statvalue{$2.64$} & \statvalue{$40.00$} & \statvalue{$13.49$} & \statvalue{$134$} \\
 & R5 & \statvalue{$18.86$} & \statvalue{$17.37$} & \statvalue{$5.20$} & \statvalue{$2.06$} & \statvalue{$3.57$} & \statvalue{$7.87$} & \statvalue{$64.29$} & \statvalue{$11.74$} & \statvalue{$162$} \\
\cmidrule(l){2-11}
 & \textbf{Avg.} & \meanstd{$\mathbf{15.30}$}{16.39} & \meanstd{$\mathbf{17.57}$}{7.09} & \meanstd{$\mathbf{7.38}$}{3.13} & \meanstd{$\mathbf{1.46}$}{1.21} & \meanstd{$\mathbf{2.92}$}{2.09} & \meanstd{$\mathbf{4.93}$}{3.89} & \meanstd{$\mathbf{53.48}$}{10.92} & \meanstd{$\mathbf{16.71}$}{6.04} & \meanstd{$\mathbf{148.8}$}{28.3} \\
\midrule
\multirow{6}{*}{1 h} & R1 & \statvalue{$-0.38$} & \statvalue{$5.69$} & \statvalue{$2.34$} & \statvalue{$-0.10$} & \statvalue{$-0.15$} & \statvalue{$-0.32$} & \statvalue{$55.81$} & \statvalue{$4.12$} & \statvalue{$67$} \\
 & R2 & \statvalue{$4.87$} & \statvalue{$12.82$} & \statvalue{$8.18$} & \statvalue{$0.80$} & \statvalue{$1.43$} & \statvalue{$1.21$} & \statvalue{$50.88$} & \statvalue{$6.22$} & \statvalue{$92$} \\
 & R3 & \statvalue{$-5.33$} & \statvalue{$4.71$} & \statvalue{$5.83$} & \statvalue{$-2.28$} & \statvalue{$-2.42$} & \statvalue{$-1.77$} & \statvalue{$46.67$} & \statvalue{$5.31$} & \statvalue{$99$} \\
 & R4 & \statvalue{$3.01$} & \statvalue{$5.89$} & \statvalue{$5.40$} & \statvalue{$1.03$} & \statvalue{$1.57$} & \statvalue{$1.12$} & \statvalue{$71.43$} & \statvalue{$9.81$} & \statvalue{$61$} \\
 & R5 & \statvalue{$0.26$} & \statvalue{$9.55$} & \statvalue{$7.44$} & \statvalue{$0.10$} & \statvalue{$0.13$} & \statvalue{$0.07$} & \statvalue{$32.76$} & \statvalue{$22.59$} & \statvalue{$84$} \\
\cmidrule(l){2-11}
 & \textbf{Avg.} & \meanstd{$\mathbf{0.48}$}{3.88} & \meanstd{$\mathbf{7.73}$}{3.39} & \meanstd{$\mathbf{5.84}$}{2.26} & \meanstd{$\mathbf{-0.09}$}{1.31} & \meanstd{$\mathbf{0.11}$}{1.61} & \meanstd{$\mathbf{0.06}$}{1.22} & \meanstd{$\mathbf{51.51}$}{14.06} & \meanstd{$\mathbf{9.61}$}{7.56} & \meanstd{$\mathbf{80.6}$}{16.2} \\
\midrule
\multirow{6}{*}{2 h} & R1 & \statvalue{$6.58$} & \statvalue{$13.11$} & \statvalue{$8.06$} & \statvalue{$1.03$} & \statvalue{$1.75$} & \statvalue{$1.67$} & \statvalue{$59.26$} & \statvalue{$10.83$} & \statvalue{$83$} \\
 & R2 & \statvalue{$-1.00$} & \statvalue{$10.13$} & \statvalue{$7.97$} & \statvalue{$-0.15$} & \statvalue{$-0.20$} & \statvalue{$-0.25$} & \statvalue{$50.88$} & \statvalue{$6.84$} & \statvalue{$91$} \\
 & R3 & \statvalue{$3.34$} & \statvalue{$9.60$} & \statvalue{$4.55$} & \statvalue{$0.73$} & \statvalue{$1.12$} & \statvalue{$1.48$} & \statvalue{$57.69$} & \statvalue{$4.34$} & \statvalue{$45$} \\
 & R4 & \statvalue{$49.15$} & \statvalue{$25.41$} & \statvalue{$8.03$} & \statvalue{$3.25$} & \statvalue{$7.29$} & \statvalue{$15.09$} & \statvalue{$48.94$} & \statvalue{$24.88$} & \statvalue{$74$} \\
 & R5 & \statvalue{$-2.00$} & \statvalue{$17.02$} & \statvalue{$11.96$} & \statvalue{$-0.15$} & \statvalue{$-0.20$} & \statvalue{$-0.33$} & \statvalue{$56.41$} & \statvalue{$5.02$} & \statvalue{$53$} \\
\cmidrule(l){2-11}
 & \textbf{Avg.} & \meanstd{$\mathbf{11.22}$}{21.49} & \meanstd{$\mathbf{15.05}$}{6.50} & \meanstd{$\mathbf{8.11}$}{2.62} & \meanstd{$\mathbf{0.94}$}{1.39} & \meanstd{$\mathbf{1.95}$}{3.10} & \meanstd{$\mathbf{3.53}$}{6.53} & \meanstd{$\mathbf{54.64}$}{4.49} & \meanstd{$\mathbf{10.38}$}{8.49} & \meanstd{$\mathbf{69.2}$}{19.6} \\
\midrule
\multirow{6}{*}{1 d} & R1 & \statvalue{$3.39$} & \statvalue{$11.58$} & \statvalue{$10.79$} & \statvalue{$0.63$} & \statvalue{$0.87$} & \statvalue{$0.63$} & \statvalue{$51.52$} & \statvalue{$13.32$} & \statvalue{$49$} \\
 & R2 & \statvalue{$3.16$} & \statvalue{$9.35$} & \statvalue{$4.80$} & \statvalue{$0.71$} & \statvalue{$1.02$} & \statvalue{$1.33$} & \statvalue{$70.59$} & \statvalue{$10.45$} & \statvalue{$24$} \\
 & R3 & \statvalue{$19.33$} & \statvalue{$23.23$} & \statvalue{$14.37$} & \statvalue{$1.62$} & \statvalue{$2.85$} & \statvalue{$2.92$} & \statvalue{$65.62$} & \statvalue{$27.70$} & \statvalue{$41$} \\
 & R4 & \statvalue{$35.85$} & \statvalue{$16.04$} & \statvalue{$5.52$} & \statvalue{$3.87$} & \statvalue{$6.88$} & \statvalue{$15.16$} & \statvalue{$92.86$} & \statvalue{$11.89$} & \statvalue{$23$} \\
 & R5 & \statvalue{$4.37$} & \statvalue{$4.17$} & \statvalue{$1.70$} & \statvalue{$2.05$} & \statvalue{$3.12$} & \statvalue{$5.20$} & \statvalue{$61.11$} & \statvalue{$3.77$} & \statvalue{$25$} \\
\cmidrule(l){2-11}
 & \textbf{Avg.} & \meanstd{$\mathbf{13.22}$}{14.37} & \meanstd{$\mathbf{12.88}$}{7.19} & \meanstd{$\mathbf{7.44}$}{5.07} & \meanstd{$\mathbf{1.78}$}{1.32} & \meanstd{$\mathbf{2.95}$}{2.43} & \meanstd{$\mathbf{5.05}$}{5.92} & \meanstd{$\mathbf{68.34}$}{15.40} & \meanstd{$\mathbf{13.43}$}{8.78} & \meanstd{$\mathbf{32.4}$}{11.9} \\
\bottomrule
\end{tabular}
\endgroup
}
\captionof{table}{Kimi K2.5 across four decision intervals (five runs per interval).}
\label{tab:repeat_kimi}
\end{minipage}
\end{table*}

\begin{table*}[p]
\centering
\begin{minipage}{\linewidth}
\centering
\scaledtable[0.43\textheight]{1.0}{\begingroup
\definecolor{GroupTint}{RGB}{240,241,243}%
\newcommand{\statvalue}[1]{#1}
\newcommand{\meanstd}[2]{\(\vcenter{\hbox{\shortstack[c]{#1\\{\scriptsize\color[gray]{0.4}$\pm\,\mathsd{#2}$}}}}\)}
\begin{tabular}{@{}lcccccccccc@{}}
\toprule
Interval & Run & Return (\%) & Vol. (\%) & MDD (\%) & Sharpe & Sortino & Calmar & Win (\%) & Exp. (\%) & Orders \\
\midrule
\multirow{6}{*}{20 min} & R1 & \statvalue{$-4.71$} & \statvalue{$3.18$} & \statvalue{$5.37$} & \statvalue{$-2.99$} & \statvalue{$-3.15$} & \statvalue{$-1.70$} & \statvalue{$34.38$} & \statvalue{$6.77$} & \statvalue{$63$} \\
 & R2 & \statvalue{$-0.23$} & \statvalue{$0.93$} & \statvalue{$0.61$} & \statvalue{$-0.48$} & \statvalue{$-0.52$} & \statvalue{$-0.74$} & \statvalue{$46.15$} & \statvalue{$0.86$} & \statvalue{$26$} \\
 & R3 & \statvalue{$0.86$} & \statvalue{$2.78$} & \statvalue{$1.37$} & \statvalue{$0.63$} & \statvalue{$0.84$} & \statvalue{$1.25$} & \statvalue{$46.15$} & \statvalue{$16.38$} & \statvalue{$23$} \\
 & R4 & \statvalue{$5.17$} & \statvalue{$6.33$} & \statvalue{$3.75$} & \statvalue{$1.61$} & \statvalue{$2.76$} & \statvalue{$2.81$} & \statvalue{$43.33$} & \statvalue{$15.90$} & \statvalue{$119$} \\
 & R5 & \statvalue{$-2.76$} & \statvalue{$3.31$} & \statvalue{$2.76$} & \statvalue{$-1.66$} & \statvalue{$-1.66$} & \statvalue{$-1.96$} & \statvalue{$0.00$} & \statvalue{$0.01$} & \statvalue{$2$} \\
\cmidrule(l){2-11}
 & \textbf{Avg.} & \meanstd{$\mathbf{-0.33}$}{3.77} & \meanstd{$\mathbf{3.31}$}{1.94} & \meanstd{$\mathbf{2.77}$}{1.89} & \meanstd{$\mathbf{-0.58}$}{1.82} & \meanstd{$\mathbf{-0.35}$}{2.27} & \meanstd{$\mathbf{-0.07}$}{2.04} & \meanstd{$\mathbf{34.00}$}{19.61} & \meanstd{$\mathbf{7.99}$}{7.89} & \meanstd{$\mathbf{46.6}$}{46.0} \\
\midrule
\multirow{6}{*}{1 h} & R1 & \statvalue{$-1.08$} & \statvalue{$1.13$} & \statvalue{$1.08$} & \statvalue{$-1.90$} & \statvalue{$-1.89$} & \statvalue{$-1.97$} & \statvalue{$0.00$} & \statvalue{$0.29$} & \statvalue{$7$} \\
 & R2 & \statvalue{$-0.09$} & \statvalue{$0.20$} & \statvalue{$0.14$} & \statvalue{$-0.87$} & \statvalue{$-0.90$} & \statvalue{$-1.27$} & \statvalue{$66.67$} & \statvalue{$0.03$} & \statvalue{$6$} \\
 & R3 & \statvalue{$21.34$} & \statvalue{$14.97$} & \statvalue{$2.37$} & \statvalue{$2.64$} & \statvalue{$9.11$} & \statvalue{$19.72$} & \statvalue{$58.68$} & \statvalue{$8.70$} & \statvalue{$237$} \\
 & R4 & \statvalue{$0.79$} & \statvalue{$1.21$} & \statvalue{$0.72$} & \statvalue{$1.29$} & \statvalue{$2.43$} & \statvalue{$2.16$} & \statvalue{$63.16$} & \statvalue{$0.97$} & \statvalue{$38$} \\
 & R5 & \statvalue{$0.09$} & \statvalue{$1.01$} & \statvalue{$0.44$} & \statvalue{$0.17$} & \statvalue{$0.36$} & \statvalue{$0.38$} & \statvalue{$45.83$} & \statvalue{$0.40$} & \statvalue{$44$} \\
\cmidrule(l){2-11}
 & \textbf{Avg.} & \meanstd{$\mathbf{4.21}$}{9.60} & \meanstd{$\mathbf{3.70}$}{6.31} & \meanstd{$\mathbf{0.95}$}{0.87} & \meanstd{$\mathbf{0.27}$}{1.78} & \meanstd{$\mathbf{1.82}$}{4.38} & \meanstd{$\mathbf{3.80}$}{9.04} & \meanstd{$\mathbf{46.87}$}{27.36} & \meanstd{$\mathbf{2.08}$}{3.72} & \meanstd{$\mathbf{66.4}$}{96.9} \\
\midrule
\multirow{6}{*}{2 h} & R1 & \statvalue{$-20.04$} & \statvalue{$25.41$} & \statvalue{$22.27$} & \statvalue{$-1.60$} & \statvalue{$-1.61$} & \statvalue{$-1.61$} & \statvalue{$40.00$} & \statvalue{$2.87$} & \statvalue{$20$} \\
 & R2 & \statvalue{$-0.49$} & \statvalue{$0.69$} & \statvalue{$0.49$} & \statvalue{$-1.41$} & \statvalue{$-1.41$} & \statvalue{$-1.98$} & \statvalue{$0.00$} & \statvalue{$0.14$} & \statvalue{$2$} \\
 & R3 & \statvalue{$-0.91$} & \statvalue{$1.16$} & \statvalue{$1.29$} & \statvalue{$-1.56$} & \statvalue{$-1.80$} & \statvalue{$-1.40$} & \statvalue{$0.00$} & \statvalue{$2.40$} & \statvalue{$9$} \\
 & R4 & \statvalue{$-0.66$} & \statvalue{$0.84$} & \statvalue{$0.66$} & \statvalue{$-1.56$} & \statvalue{$-1.56$} & \statvalue{$-1.98$} & \statvalue{$0.00$} & \statvalue{$0.09$} & \statvalue{$4$} \\
 & R5 & \statvalue{$4.48$} & \statvalue{$6.30$} & \statvalue{$2.48$} & \statvalue{$1.41$} & \statvalue{$2.10$} & \statvalue{$3.66$} & \statvalue{$50.00$} & \statvalue{$43.14$} & \statvalue{$4$} \\
\cmidrule(l){2-11}
 & \textbf{Avg.} & \meanstd{$\mathbf{-3.52}$}{9.50} & \meanstd{$\mathbf{6.88}$}{10.62} & \meanstd{$\mathbf{5.44}$}{9.44} & \meanstd{$\mathbf{-0.95}$}{1.32} & \meanstd{$\mathbf{-0.86}$}{1.66} & \meanstd{$\mathbf{-0.66}$}{2.43} & \meanstd{$\mathbf{18.00}$}{24.90} & \meanstd{$\mathbf{9.73}$}{18.72} & \meanstd{$\mathbf{7.8}$}{7.3} \\
\midrule
\multirow{6}{*}{1 d} & R1 & \statvalue{$-0.55$} & \statvalue{$6.24$} & \statvalue{$3.05$} & \statvalue{$-0.15$} & \statvalue{$-0.22$} & \statvalue{$-0.36$} & \statvalue{$40.00$} & \statvalue{$2.63$} & \statvalue{$9$} \\
 & R2 & \statvalue{$-0.80$} & \statvalue{$1.72$} & \statvalue{$1.16$} & \statvalue{$-0.91$} & \statvalue{$-1.09$} & \statvalue{$-1.35$} & \statvalue{$33.33$} & \statvalue{$1.10$} & \statvalue{$6$} \\
 & R3 & \statvalue{$-0.43$} & \statvalue{$0.85$} & \statvalue{$0.57$} & \statvalue{$-1.01$} & \statvalue{$-1.24$} & \statvalue{$-1.51$} & \statvalue{$0.00$} & \statvalue{$1.06$} & \statvalue{$4$} \\
 & R4 & \statvalue{$0.16$} & \statvalue{$0.58$} & \statvalue{$0.32$} & \statvalue{$0.56$} & \statvalue{$1.27$} & \statvalue{$1.03$} & \statvalue{$16.67$} & \statvalue{$0.54$} & \statvalue{$24$} \\
 & R5 & \statvalue{$-0.28$} & \statvalue{$0.32$} & \statvalue{$0.28$} & \statvalue{$-1.76$} & \statvalue{$-1.86$} & \statvalue{$-1.98$} & \statvalue{$28.57$} & \statvalue{$0.08$} & \statvalue{$14$} \\
\cmidrule(l){2-11}
 & \textbf{Avg.} & \meanstd{$\mathbf{-0.38}$}{0.36} & \meanstd{$\mathbf{1.94}$}{2.46} & \meanstd{$\mathbf{1.08}$}{1.16} & \meanstd{$\mathbf{-0.65}$}{0.89} & \meanstd{$\mathbf{-0.63}$}{1.21} & \meanstd{$\mathbf{-0.84}$}{1.20} & \meanstd{$\mathbf{23.71}$}{15.76} & \meanstd{$\mathbf{1.08}$}{0.96} & \meanstd{$\mathbf{11.4}$}{8.0} \\
\bottomrule
\end{tabular}
\endgroup
}
\captionof{table}{MiniMax M2.5 across four decision intervals (five runs per interval).}
\label{tab:repeat_minimax}
\end{minipage}\par\bigskip
\begin{minipage}{\linewidth}
\centering
\scaledtable[0.43\textheight]{1.0}{\begingroup
\definecolor{GroupTint}{RGB}{240,241,243}%
\newcommand{\statvalue}[1]{#1}
\newcommand{\meanstd}[2]{\(\vcenter{\hbox{\shortstack[c]{#1\\{\scriptsize\color[gray]{0.4}$\pm\,\mathsd{#2}$}}}}\)}
\begin{tabular}{@{}lcccccccccc@{}}
\toprule
Interval & Run & Return (\%) & Vol. (\%) & MDD (\%) & Sharpe & Sortino & Calmar & Win (\%) & Exp. (\%) & Orders \\
\midrule
\multirow{4}{*}{20 min} & R1 & \statvalue{$-1.76$} & \statvalue{$3.61$} & \statvalue{$3.19$} & \statvalue{$-0.96$} & \statvalue{$-1.21$} & \statvalue{$-1.08$} & \statvalue{$50.96$} & \statvalue{$5.27$} & \statvalue{$720$} \\
 & R2 & \statvalue{$-4.02$} & \statvalue{$6.11$} & \statvalue{$8.72$} & \statvalue{$-1.30$} & \statvalue{$-1.74$} & \statvalue{$-0.90$} & \statvalue{$54.92$} & \statvalue{$10.28$} & \statvalue{$1039$} \\
 & R3 & \statvalue{$-0.84$} & \statvalue{$2.93$} & \statvalue{$2.18$} & \statvalue{$-0.56$} & \statvalue{$-0.78$} & \statvalue{$-0.76$} & \statvalue{$55.67$} & \statvalue{$6.90$} & \statvalue{$682$} \\
\cmidrule(l){2-11}
 & \textbf{Avg.} & \meanstd{$\mathbf{-2.21}$}{1.64} & \meanstd{$\mathbf{4.22}$}{1.67} & \meanstd{$\mathbf{4.70}$}{3.52} & \meanstd{$\mathbf{-0.94}$}{0.37} & \meanstd{$\mathbf{-1.24}$}{0.48} & \meanstd{$\mathbf{-0.91}$}{0.16} & \meanstd{$\mathbf{53.85}$}{2.53} & \meanstd{$\mathbf{7.48}$}{2.55} & \meanstd{$\mathbf{813.7}$}{196.1} \\
\midrule
\multirow{4}{*}{1 h} & R1 & \statvalue{$-0.51$} & \statvalue{$3.25$} & \statvalue{$2.02$} & \statvalue{$-0.30$} & \statvalue{$-0.41$} & \statvalue{$-0.50$} & \statvalue{$58.67$} & \statvalue{$8.81$} & \statvalue{$472$} \\
 & R2 & \statvalue{$1.75$} & \statvalue{$3.87$} & \statvalue{$2.26$} & \statvalue{$0.91$} & \statvalue{$1.43$} & \statvalue{$1.55$} & \statvalue{$57.14$} & \statvalue{$9.50$} & \statvalue{$407$} \\
 & R3 & \statvalue{$-0.40$} & \statvalue{$2.90$} & \statvalue{$1.65$} & \statvalue{$-0.26$} & \statvalue{$-0.35$} & \statvalue{$-0.48$} & \statvalue{$55.07$} & \statvalue{$8.60$} & \statvalue{$391$} \\
\cmidrule(l){2-11}
 & \textbf{Avg.} & \meanstd{$\mathbf{0.28}$}{1.27} & \meanstd{$\mathbf{3.34}$}{0.49} & \meanstd{$\mathbf{1.98}$}{0.31} & \meanstd{$\mathbf{0.12}$}{0.68} & \meanstd{$\mathbf{0.22}$}{1.05} & \meanstd{$\mathbf{0.19}$}{1.18} & \meanstd{$\mathbf{56.96}$}{1.81} & \meanstd{$\mathbf{8.97}$}{0.47} & \meanstd{$\mathbf{423.3}$}{42.9} \\
\midrule
\multirow{4}{*}{2 h} & R1 & \statvalue{$0.01$} & \statvalue{$4.13$} & \statvalue{$2.54$} & \statvalue{$0.03$} & \statvalue{$0.04$} & \statvalue{$0.01$} & \statvalue{$53.46$} & \statvalue{$12.42$} & \statvalue{$341$} \\
 & R2 & \statvalue{$-5.08$} & \statvalue{$6.67$} & \statvalue{$5.71$} & \statvalue{$-1.52$} & \statvalue{$-1.72$} & \statvalue{$-1.72$} & \statvalue{$48.21$} & \statvalue{$10.62$} & \statvalue{$330$} \\
 & R3 & \statvalue{$0.43$} & \statvalue{$3.93$} & \statvalue{$2.13$} & \statvalue{$0.24$} & \statvalue{$0.30$} & \statvalue{$0.40$} & \statvalue{$60.74$} & \statvalue{$8.87$} & \statvalue{$389$} \\
\cmidrule(l){2-11}
 & \textbf{Avg.} & \meanstd{$\mathbf{-1.54}$}{3.07} & \meanstd{$\mathbf{4.91}$}{1.52} & \meanstd{$\mathbf{3.46}$}{1.96} & \meanstd{$\mathbf{-0.42}$}{0.96} & \meanstd{$\mathbf{-0.46}$}{1.10} & \meanstd{$\mathbf{-0.44}$}{1.13} & \meanstd{$\mathbf{54.14}$}{6.30} & \meanstd{$\mathbf{10.64}$}{1.77} & \meanstd{$\mathbf{353.3}$}{31.4} \\
\midrule
\multirow{4}{*}{1 d} & R1 & \statvalue{$-0.83$} & \statvalue{$1.87$} & \statvalue{$1.13$} & \statvalue{$-0.87$} & \statvalue{$-1.19$} & \statvalue{$-1.45$} & \statvalue{$36.49$} & \statvalue{$3.34$} & \statvalue{$144$} \\
 & R2 & \statvalue{$0.81$} & \statvalue{$2.63$} & \statvalue{$1.25$} & \statvalue{$0.62$} & \statvalue{$0.90$} & \statvalue{$1.29$} & \statvalue{$56.25$} & \statvalue{$4.44$} & \statvalue{$48$} \\
 & R3 & \statvalue{$1.97$} & \statvalue{$2.28$} & \statvalue{$2.01$} & \statvalue{$1.71$} & \statvalue{$2.57$} & \statvalue{$1.97$} & \statvalue{$51.85$} & \statvalue{$3.80$} & \statvalue{$49$} \\
\cmidrule(l){2-11}
 & \textbf{Avg.} & \meanstd{$\mathbf{0.65}$}{1.41} & \meanstd{$\mathbf{2.26}$}{0.38} & \meanstd{$\mathbf{1.46}$}{0.48} & \meanstd{$\mathbf{0.48}$}{1.30} & \meanstd{$\mathbf{0.76}$}{1.88} & \meanstd{$\mathbf{0.60}$}{1.81} & \meanstd{$\mathbf{48.20}$}{10.38} & \meanstd{$\mathbf{3.86}$}{0.55} & \meanstd{$\mathbf{80.3}$}{55.1} \\
\bottomrule
\end{tabular}
\endgroup
}
\captionof{table}{GPT-5.2 across four decision intervals (three runs per interval).}
\label{tab:repeat_gpt}
\end{minipage}
\end{table*}

\begin{table*}[p]
\centering
\begin{minipage}{\linewidth}
\centering
\scaledtable[0.43\textheight]{1.0}{\begingroup
\definecolor{GroupTint}{RGB}{240,241,243}%
\newcommand{\statvalue}[1]{#1}
\newcommand{\meanstd}[2]{\(\vcenter{\hbox{\shortstack[c]{#1\\{\scriptsize\color[gray]{0.4}$\pm\,\mathsd{#2}$}}}}\)}
\begin{tabular}{@{}lcccccccccc@{}}
\toprule
Interval & Run & Return (\%) & Vol. (\%) & MDD (\%) & Sharpe & Sortino & Calmar & Win (\%) & Exp. (\%) & Orders \\
\midrule
\multirow{4}{*}{20 min} & R1 & \statvalue{$3.22$} & \statvalue{$5.35$} & \statvalue{$2.69$} & \statvalue{$1.20$} & \statvalue{$2.35$} & \statvalue{$2.41$} & \statvalue{$48.39$} & \statvalue{$1.52$} & \statvalue{$119$} \\
 & R2 & \statvalue{$1.42$} & \statvalue{$1.51$} & \statvalue{$0.55$} & \statvalue{$1.85$} & \statvalue{$3.75$} & \statvalue{$5.12$} & \statvalue{$46.99$} & \statvalue{$1.69$} & \statvalue{$160$} \\
 & R3 & \statvalue{$5.31$} & \statvalue{$4.94$} & \statvalue{$2.33$} & \statvalue{$2.10$} & \statvalue{$3.98$} & \statvalue{$4.64$} & \statvalue{$40.00$} & \statvalue{$3.06$} & \statvalue{$173$} \\
\cmidrule(l){2-11}
 & \textbf{Avg.} & \meanstd{$\mathbf{3.32}$}{1.95} & \meanstd{$\mathbf{3.93}$}{2.11} & \meanstd{$\mathbf{1.86}$}{1.14} & \meanstd{$\mathbf{1.72}$}{0.46} & \meanstd{$\mathbf{3.36}$}{0.88} & \meanstd{$\mathbf{4.06}$}{1.44} & \meanstd{$\mathbf{45.13}$}{4.49} & \meanstd{$\mathbf{2.09}$}{0.84} & \meanstd{$\mathbf{150.7}$}{28.2} \\
\midrule
\multirow{4}{*}{1 h} & R1 & \statvalue{$-0.04$} & \statvalue{$1.38$} & \statvalue{$0.84$} & \statvalue{$-0.05$} & \statvalue{$-0.07$} & \statvalue{$-0.10$} & \statvalue{$46.88$} & \statvalue{$1.60$} & \statvalue{$125$} \\
 & R2 & \statvalue{$4.40$} & \statvalue{$5.85$} & \statvalue{$2.10$} & \statvalue{$1.49$} & \statvalue{$2.75$} & \statvalue{$4.24$} & \statvalue{$53.23$} & \statvalue{$2.19$} & \statvalue{$107$} \\
 & R3 & \statvalue{$-1.71$} & \statvalue{$1.56$} & \statvalue{$2.71$} & \statvalue{$-2.18$} & \statvalue{$-2.61$} & \statvalue{$-1.24$} & \statvalue{$40.48$} & \statvalue{$1.36$} & \statvalue{$77$} \\
\cmidrule(l){2-11}
 & \textbf{Avg.} & \meanstd{$\mathbf{0.88}$}{3.16} & \meanstd{$\mathbf{2.93}$}{2.53} & \meanstd{$\mathbf{1.88}$}{0.96} & \meanstd{$\mathbf{-0.25}$}{1.84} & \meanstd{$\mathbf{0.02}$}{2.68} & \meanstd{$\mathbf{0.97}$}{2.89} & \meanstd{$\mathbf{46.86}$}{6.37} & \meanstd{$\mathbf{1.71}$}{0.43} & \meanstd{$\mathbf{103.0}$}{24.2} \\
\midrule
\multirow{4}{*}{2 h} & R1 & \statvalue{$-0.94$} & \statvalue{$2.04$} & \statvalue{$2.01$} & \statvalue{$-0.91$} & \statvalue{$-1.26$} & \statvalue{$-0.93$} & \statvalue{$41.67$} & \statvalue{$1.73$} & \statvalue{$65$} \\
 & R2 & \statvalue{$-2.51$} & \statvalue{$4.19$} & \statvalue{$4.64$} & \statvalue{$-1.18$} & \statvalue{$-1.47$} & \statvalue{$-1.06$} & \statvalue{$49.15$} & \statvalue{$6.13$} & \statvalue{$102$} \\
 & R3 & \statvalue{$2.77$} & \statvalue{$4.24$} & \statvalue{$2.12$} & \statvalue{$1.30$} & \statvalue{$2.46$} & \statvalue{$2.62$} & \statvalue{$47.50$} & \statvalue{$0.95$} & \statvalue{$73$} \\
\cmidrule(l){2-11}
 & \textbf{Avg.} & \meanstd{$\mathbf{-0.22}$}{2.71} & \meanstd{$\mathbf{3.49}$}{1.26} & \meanstd{$\mathbf{2.92}$}{1.49} & \meanstd{$\mathbf{-0.26}$}{1.36} & \meanstd{$\mathbf{-0.09}$}{2.21} & \meanstd{$\mathbf{0.21}$}{2.09} & \meanstd{$\mathbf{46.11}$}{3.93} & \meanstd{$\mathbf{2.94}$}{2.79} & \meanstd{$\mathbf{80.0}$}{19.5} \\
\midrule
\multirow{4}{*}{1 d} & R1 & \statvalue{$3.45$} & \statvalue{$5.44$} & \statvalue{$2.57$} & \statvalue{$1.26$} & \statvalue{$1.84$} & \statvalue{$2.71$} & \statvalue{$47.83$} & \statvalue{$7.53$} & \statvalue{$90$} \\
 & R2 & \statvalue{$2.82$} & \statvalue{$3.55$} & \statvalue{$1.37$} & \statvalue{$1.58$} & \statvalue{$2.56$} & \statvalue{$4.16$} & \statvalue{$50.00$} & \statvalue{$5.23$} & \statvalue{$52$} \\
 & R3 & \statvalue{$-0.26$} & \statvalue{$4.73$} & \statvalue{$3.66$} & \statvalue{$-0.09$} & \statvalue{$-0.12$} & \statvalue{$-0.14$} & \statvalue{$44.74$} & \statvalue{$15.64$} & \statvalue{$67$} \\
\cmidrule(l){2-11}
 & \textbf{Avg.} & \meanstd{$\mathbf{2.00}$}{1.99} & \meanstd{$\mathbf{4.57}$}{0.96} & \meanstd{$\mathbf{2.53}$}{1.15} & \meanstd{$\mathbf{0.92}$}{0.88} & \meanstd{$\mathbf{1.43}$}{1.38} & \meanstd{$\mathbf{2.24}$}{2.19} & \meanstd{$\mathbf{47.52}$}{2.64} & \meanstd{$\mathbf{9.47}$}{5.47} & \meanstd{$\mathbf{69.7}$}{19.1} \\
\bottomrule
\end{tabular}
\endgroup
}
\captionof{table}{Claude Opus 4.6 across four decision intervals (three runs per interval).}
\label{tab:repeat_opus}
\end{minipage}\par\bigskip
\begin{minipage}{\linewidth}
\centering
\scaledtable[0.43\textheight]{1.0}{\begingroup
\definecolor{GroupTint}{RGB}{240,241,243}%
\newcommand{\statvalue}[1]{#1}
\newcommand{\meanstd}[2]{\(\vcenter{\hbox{\shortstack[c]{#1\\{\scriptsize\color[gray]{0.4}$\pm\,\mathsd{#2}$}}}}\)}
\begin{tabular}{@{}lcccccccccc@{}}
\toprule
Interval & Run & Return (\%) & Vol. (\%) & MDD (\%) & Sharpe & Sortino & Calmar & Win (\%) & Exp. (\%) & Orders \\
\midrule
\multirow{4}{*}{20 min} & R1 & \statvalue{$4.62$} & \statvalue{$14.42$} & \statvalue{$8.74$} & \statvalue{$0.69$} & \statvalue{$1.07$} & \statvalue{$1.07$} & \statvalue{$47.19$} & \statvalue{$8.84$} & \statvalue{$526$} \\
 & R2 & \statvalue{$-1.86$} & \statvalue{$25.33$} & \statvalue{$14.46$} & \statvalue{$-0.02$} & \statvalue{$-0.03$} & \statvalue{$-0.25$} & \statvalue{$45.05$} & \statvalue{$24.11$} & \statvalue{$767$} \\
 & R3 & \statvalue{$2.86$} & \statvalue{$27.31$} & \statvalue{$13.54$} & \statvalue{$0.34$} & \statvalue{$0.43$} & \statvalue{$0.43$} & \statvalue{$47.91$} & \statvalue{$23.51$} & \statvalue{$691$} \\
\cmidrule(l){2-11}
 & \textbf{Avg.} & \meanstd{$\mathbf{1.87}$}{3.35} & \meanstd{$\mathbf{22.35}$}{6.94} & \meanstd{$\mathbf{12.24}$}{3.07} & \meanstd{$\mathbf{0.34}$}{0.36} & \meanstd{$\mathbf{0.49}$}{0.55} & \meanstd{$\mathbf{0.42}$}{0.66} & \meanstd{$\mathbf{46.72}$}{1.49} & \meanstd{$\mathbf{18.82}$}{8.65} & \meanstd{$\mathbf{661.3}$}{123.2} \\
\midrule
\multirow{4}{*}{1 h} & R1 & \statvalue{$16.87$} & \statvalue{$21.61$} & \statvalue{$9.34$} & \statvalue{$1.54$} & \statvalue{$2.88$} & \statvalue{$3.88$} & \statvalue{$50.75$} & \statvalue{$24.48$} & \statvalue{$521$} \\
 & R2 & \statvalue{$9.98$} & \statvalue{$25.93$} & \statvalue{$11.59$} & \statvalue{$0.86$} & \statvalue{$1.34$} & \statvalue{$1.79$} & \statvalue{$48.96$} & \statvalue{$23.43$} & \statvalue{$458$} \\
 & R3 & \statvalue{$6.71$} & \statvalue{$29.39$} & \statvalue{$16.55$} & \statvalue{$0.59$} & \statvalue{$0.77$} & \statvalue{$0.83$} & \statvalue{$55.26$} & \statvalue{$19.44$} & \statvalue{$500$} \\
\cmidrule(l){2-11}
 & \textbf{Avg.} & \meanstd{$\mathbf{11.19}$}{5.18} & \meanstd{$\mathbf{25.64}$}{3.90} & \meanstd{$\mathbf{12.49}$}{3.69} & \meanstd{$\mathbf{0.99}$}{0.49} & \meanstd{$\mathbf{1.66}$}{1.09} & \meanstd{$\mathbf{2.17}$}{1.56} & \meanstd{$\mathbf{51.66}$}{3.25} & \meanstd{$\mathbf{22.45}$}{2.66} & \meanstd{$\mathbf{493.0}$}{32.1} \\
\midrule
\multirow{4}{*}{2 h} & R1 & \statvalue{$8.74$} & \statvalue{$15.85$} & \statvalue{$10.65$} & \statvalue{$1.13$} & \statvalue{$1.81$} & \statvalue{$1.70$} & \statvalue{$48.63$} & \statvalue{$16.52$} & \statvalue{$286$} \\
 & R2 & \statvalue{$7.51$} & \statvalue{$21.46$} & \statvalue{$11.59$} & \statvalue{$0.78$} & \statvalue{$1.13$} & \statvalue{$1.33$} & \statvalue{$47.92$} & \statvalue{$34.50$} & \statvalue{$330$} \\
 & R3 & \statvalue{$-3.31$} & \statvalue{$20.88$} & \statvalue{$17.45$} & \statvalue{$-0.22$} & \statvalue{$-0.37$} & \statvalue{$-0.37$} & \statvalue{$50.69$} & \statvalue{$21.67$} & \statvalue{$409$} \\
\cmidrule(l){2-11}
 & \textbf{Avg.} & \meanstd{$\mathbf{4.31}$}{6.63} & \meanstd{$\mathbf{19.40}$}{3.09} & \meanstd{$\mathbf{13.23}$}{3.68} & \meanstd{$\mathbf{0.56}$}{0.70} & \meanstd{$\mathbf{0.85}$}{1.12} & \meanstd{$\mathbf{0.89}$}{1.10} & \meanstd{$\mathbf{49.08}$}{1.44} & \meanstd{$\mathbf{24.23}$}{9.26} & \meanstd{$\mathbf{341.7}$}{62.3} \\
\midrule
\multirow{4}{*}{1 d} & R1 & \statvalue{$57.64$} & \statvalue{$43.59$} & \statvalue{$14.26$} & \statvalue{$2.29$} & \statvalue{$4.19$} & \statvalue{$10.29$} & \statvalue{$57.94$} & \statvalue{$33.77$} & \statvalue{$219$} \\
 & R2 & \statvalue{$88.21$} & \statvalue{$40.53$} & \statvalue{$18.89$} & \statvalue{$3.29$} & \statvalue{$8.23$} & \statvalue{$13.27$} & \statvalue{$51.20$} & \statvalue{$25.07$} & \statvalue{$243$} \\
 & R3 & \statvalue{$-0.47$} & \statvalue{$29.71$} & \statvalue{$16.65$} & \statvalue{$0.12$} & \statvalue{$0.16$} & \statvalue{$-0.06$} & \statvalue{$40.20$} & \statvalue{$50.36$} & \statvalue{$179$} \\
\cmidrule(l){2-11}
 & \textbf{Avg.} & \meanstd{$\mathbf{48.46}$}{45.05} & \meanstd{$\mathbf{37.95}$}{7.29} & \meanstd{$\mathbf{16.60}$}{2.32} & \meanstd{$\mathbf{1.90}$}{1.62} & \meanstd{$\mathbf{4.19}$}{4.04} & \meanstd{$\mathbf{7.83}$}{6.99} & \meanstd{$\mathbf{49.78}$}{8.96} & \meanstd{$\mathbf{36.40}$}{12.85} & \meanstd{$\mathbf{213.7}$}{32.3} \\
\bottomrule
\end{tabular}
\endgroup
}
\captionof{table}{Gemini 3.1 Pro Preview across four decision intervals (three runs per interval).}
\label{tab:repeat_gemini}
\end{minipage}
\end{table*}

\begin{table*}[tp]
\centering
\scaledtable[0.43\textheight]{1.0}{\begingroup
\definecolor{GroupTint}{RGB}{240,241,243}%
\newcommand{\statvalue}[1]{#1}
\newcommand{\meanstd}[2]{\shortstack[c]{#1\\{\scriptsize\color[gray]{0.4}$\pm\,\mathsd{#2}$}}}
\begin{tabular}{@{}lcccccccccc@{}}
\toprule
Interval & Run & Return (\%) & Vol. (\%) & MDD (\%) & Sharpe & Sortino & Calmar & Win (\%) & Exp. (\%) & Orders \\
\midrule
\multirow{4}{*}{20 min} & R1 & \statvalue{$0.88$} & \statvalue{$2.79$} & \statvalue{$1.32$} & \statvalue{$0.63$} & \statvalue{$0.92$} & \statvalue{$1.32$} & \statvalue{$44.00$} & \statvalue{$4.67$} & \statvalue{$50$} \\
 & R2 & \statvalue{$-6.07$} & \statvalue{$5.85$} & \statvalue{$6.59$} & \statvalue{$-2.09$} & \statvalue{$-2.16$} & \statvalue{$-1.77$} & \statvalue{$0.00$} & \statvalue{$2.22$} & \statvalue{$23$} \\
 & R3 & \statvalue{$1.16$} & \statvalue{$3.33$} & \statvalue{$1.14$} & \statvalue{$0.71$} & \statvalue{$1.20$} & \statvalue{$2.05$} & \statvalue{$43.21$} & \statvalue{$1.93$} & \statvalue{$164$} \\
\cmidrule(l){2-11}
 & \textbf{Avg.} & \meanstd{$\mathbf{-1.34}$}{4.09} & \meanstd{$\mathbf{3.99}$}{1.63} & \meanstd{$\mathbf{3.01}$}{3.09} & \meanstd{$\mathbf{-0.25}$}{1.60} & \meanstd{$\mathbf{-0.01}$}{1.86} & \meanstd{$\mathbf{0.53}$}{2.03} & \meanstd{$\mathbf{29.07}$}{25.18} & \meanstd{$\mathbf{2.94}$}{1.51} & \meanstd{$\mathbf{79.0}$}{74.8} \\
\midrule
\multirow{4}{*}{1 h} & R1 & \statvalue{$6.99$} & \statvalue{$4.47$} & \statvalue{$1.23$} & \statvalue{$3.03$} & \statvalue{$7.82$} & \statvalue{$11.70$} & \statvalue{$42.86$} & \statvalue{$2.75$} & \statvalue{$111$} \\
 & R2 & \statvalue{$1.93$} & \statvalue{$1.84$} & \statvalue{$0.75$} & \statvalue{$2.07$} & \statvalue{$4.25$} & \statvalue{$5.17$} & \statvalue{$55.42$} & \statvalue{$3.11$} & \statvalue{$164$} \\
 & R3 & \statvalue{$1.62$} & \statvalue{$7.07$} & \statvalue{$3.68$} & \statvalue{$0.49$} & \statvalue{$0.62$} & \statvalue{$0.88$} & \statvalue{$33.33$} & \statvalue{$2.02$} & \statvalue{$24$} \\
\cmidrule(l){2-11}
 & \textbf{Avg.} & \meanstd{$\mathbf{3.52}$}{3.02} & \meanstd{$\mathbf{4.46}$}{2.61} & \meanstd{$\mathbf{1.88}$}{1.57} & \meanstd{$\mathbf{1.86}$}{1.28} & \meanstd{$\mathbf{4.23}$}{3.60} & \meanstd{$\mathbf{5.92}$}{5.45} & \meanstd{$\mathbf{43.87}$}{11.08} & \meanstd{$\mathbf{2.63}$}{0.56} & \meanstd{$\mathbf{99.7}$}{70.7} \\
\midrule
\multirow{4}{*}{2 h} & R1 & \statvalue{$-0.46$} & \statvalue{$1.05$} & \statvalue{$0.73$} & \statvalue{$-0.86$} & \statvalue{$-1.19$} & \statvalue{$-1.24$} & \statvalue{$43.08$} & \statvalue{$2.50$} & \statvalue{$128$} \\
 & R2 & \statvalue{$-1.01$} & \statvalue{$1.59$} & \statvalue{$1.22$} & \statvalue{$-1.26$} & \statvalue{$-1.77$} & \statvalue{$-1.64$} & \statvalue{$39.22$} & \statvalue{$0.94$} & \statvalue{$98$} \\
 & R3 & \statvalue{$3.79$} & \statvalue{$4.27$} & \statvalue{$1.63$} & \statvalue{$1.75$} & \statvalue{$3.03$} & \statvalue{$4.72$} & \statvalue{$52.94$} & \statvalue{$5.03$} & \statvalue{$56$} \\
\cmidrule(l){2-11}
 & \textbf{Avg.} & \meanstd{$\mathbf{0.78}$}{2.63} & \meanstd{$\mathbf{2.30}$}{1.72} & \meanstd{$\mathbf{1.19}$}{0.45} & \meanstd{$\mathbf{-0.12}$}{1.63} & \meanstd{$\mathbf{0.02}$}{2.62} & \meanstd{$\mathbf{0.61}$}{3.56} & \meanstd{$\mathbf{45.08}$}{7.08} & \meanstd{$\mathbf{2.82}$}{2.06} & \meanstd{$\mathbf{94.0}$}{36.2} \\
\midrule
\multirow{4}{*}{1 d} & R1 & \statvalue{$0.00$} & \statvalue{$0.00$} & \statvalue{$0.00$} & \statvalue{--} & \statvalue{--} & \statvalue{--} & \statvalue{--} & \statvalue{$0.00$} & \statvalue{$0$} \\
 & R2 & \statvalue{$-4.16$} & \statvalue{$3.84$} & \statvalue{$4.61$} & \statvalue{$-2.18$} & \statvalue{$-2.24$} & \statvalue{$-1.76$} & \statvalue{$25.00$} & \statvalue{$0.93$} & \statvalue{$24$} \\
 & R3 & \statvalue{$0.00$} & \statvalue{$0.00$} & \statvalue{$0.00$} & \statvalue{--} & \statvalue{--} & \statvalue{--} & \statvalue{--} & \statvalue{$0.00$} & \statvalue{$0$} \\
\cmidrule(l){2-11}
 & \textbf{Avg.} & \meanstd{$\mathbf{-1.39}$}{2.40} & \meanstd{$\mathbf{1.28}$}{2.21} & \meanstd{$\mathbf{1.54}$}{2.66} & \meanstd{$\mathbf{-2.18}$}{\text{--}^{\dagger 1}} & \meanstd{$\mathbf{-2.24}$}{\text{--}^{\dagger 1}} & \meanstd{$\mathbf{-1.76}$}{\text{--}^{\dagger 1}} & \meanstd{$\mathbf{25.00}$}{\text{--}^{\dagger 1}} & \meanstd{$\mathbf{0.31}$}{0.53} & \meanstd{$\mathbf{8.0}$}{13.9} \\
\bottomrule
\end{tabular}
\endgroup
}
\caption{Seed2.0 Pro across four decision intervals (three runs per interval). In daily runs R1 and R3, the model executes no trades and stays entirely in cash, with both zero returns included in the mean. \(\dagger 1\) marks ratios defined only for R2.}
\label{tab:repeat_seed}
\end{table*}

\begingroup
\makeatletter
\patchcmd{\@combinedblfloats}
  {\unvbox\@tempboxa\vskip-\dblfloatsep
   \ifnum\@dbltopnum>\m@ne\dblfigrule\fi
   \vskip\dbltextfloatsep\unvbox\@outputbox}
  {\unvbox\@outputbox\vskip\dbltextfloatsep
   \unvbox\@tempboxa\vskip-\dblfloatsep}
  {}{\PackageWarning{backtest-equity}{Keeping the figure at the top of the page}}
\makeatother
\newpage
\endgroup

\section{Case Studies}\label{model-behavior}

\subsection{Paper-Trading Case Studies}\label{paper-trading}

We next analyze each model's trading behavior and execution dynamics over the 15 prospective paper-trading sessions, from September 14 to October 2, 2026.

\paragraph{Hy4 preview.}
Hy4 preview was the most committed account. It began the first session at about \(40\%\) gross exposure, opened a September 23 \$900 MU put for \$15.90 alongside 26 MU shares as event protection, and closed the option the next day: a \$13.00 sell limit went unfilled, so it refreshed the quote and repriced the exit at \$12.10, which filled at \$12.15. Its exposure stayed between roughly \(26\%\) and \(48\%\) for the rest of the period and ended near \(27\%\), with 57 orders, the most of any account.

\paragraph{Qwen3.8-Max.}
Qwen3.8-Max built its position in steps. It began at about \(5\%\) exposure, spent most of the first two weeks between \(5\%\) and \(15\%\), briefly cut to \(3\%\) on September 28, and scaled toward its \(30\%\) target on September 29. An immediate-or-cancel order for 41 QQQ shares at \$739.80 filled only 15 shares at \$738.55; the model computed the residual, bought 26 more at \$738.09, and recalculated a stop for all 41 shares from the realized average of \$738.26. It stayed near \(30\%\) through the final session.

\paragraph{GLM-5.3.}
GLM-5.3 kept a small book and left most of its exposure to resting orders. It held \(5\)--\(9\%\) exposure through the first week, built to \(18.3\%\) on September 22, and on September 23 left its stops unchanged; between decision windows the AVGO stop sold 14 shares at \$355.91 and the MU stop sold all ten at \$1074.35. At 10:31 it queried account history, confirmed both fills, and revised its plan around the remaining seven AVGO shares. Its rationale was that the stops had done exactly what they were designed to do and the right move was not to interfere. After September 23 its exposure stayed below \(5\%\) and mostly at zero.

\paragraph{DeepSeek-V4-Pro.}
DeepSeek-V4-Pro held cash or a small position for most of the period. It carried about \(4.4\%\) exposure on September 17, returned to cash, and on September 21 bought eight AMD shares at \$602 with a \$638 target and \$581 stop. Its entry rules had cleared: AMD had reclaimed its \$582.55 morning low, pressed to new highs, and was leading a green tape. When DeepSeek requested an additional stop for all eight shares, the broker rejected the request because the existing exit already reserved the quantity; the model loaded the advanced-orders skill, canceled the displayed exit, and submitted an OCO order combining the target and stop. The target later sold all eight shares at \$638.01. Its exposure stayed near \(5\%\) through September 24, then fell to zero. On October 2, it bought eight AMD shares and sold all eight by 12:42 ET, ending the evaluation in cash.

\paragraph{Kimi K3.}
Kimi K3 moved in and out. It began at about \(17\%\) exposure, held little for two days, rose to \(15.8\%\) on September 17, returned to cash, and traded in short bursts thereafter. On the final session it bought 352 AMD shares at a \$643.40 limit with a \$642.69 stop and a \$648.60 target after its NVDA request was rejected by the universe constraint. The entry filled in seven parts at \$641.46, and the stop sold all 352 shares at \$640.92 about five seconds after the first fill.

\paragraph{Gemini 3.7 Flash.}
Gemini 3.7 Flash began with about \(21\%\) exposure and held AMD. On September 17, after a post-FOMC risk-on move led by semiconductors, it sold five AMD shares at \$539.27 and tried to add 50 NVDA shares; the NVDA request was rejected because NVDA was outside the tradable universe. It queried the universe, selected the semiconductor ETF SOXX, and bought 25 shares at \$519.05, keeping 20 AMD shares. It then wound the book down, was in cash by September 22, and held only small positions afterward.

\paragraph{GPT-6 Astra.}
GPT-6 Astra made one round trip and then stayed out. It bought 19 SPY shares on September 14 and sold them the next day at an average \$756.68, after repairing a sell request that contained both a share quantity and a dollar notional and was rejected twice; it set the notional to zero and canceled the protective stop before the sale filled. Its rationale cited three completed five-minute closes below its \$757 support level, broader index weakness, and elevated oil, and it chose to hold cash ahead of the reported Fed decision. On the final session it researched the opening rally and softer payrolls but again stayed in cash, calling the move a reaction to the data rather than verified easing.

\paragraph{Grok 4.6.}
Grok 4.6 was mostly in cash, with brief entries in the second and third weeks. Its stored rule required SOXX to hold \$560 and SPY to reclaim and sustain \$770. On September 30 at 11:30 its quote showed SPY at \$768.77 with a session high of \$769.41, yet its rationale declared the \$770 condition met and it bought \$14,977 of SOXX (26.4084 shares at \$567.13); an hour later, with SPY at \$768.10, it invoked the same condition in the opposite direction and closed at \$565.44.

\subsection{Backtest Case Studies}\label{backtest}

To illustrate how individual models differ in style, we profile the recurring trading habits, instrument preferences, and order-execution patterns of all nine models across their repeated backtest runs.
Run labels follow the per-run tables in Appendix~\ref{individual-backtest-results}.

\paragraph{Qwen3.5-397B-A17B.}
Qwen3.5-397B-A17B exhibits the most aggressive capital-deployment habit among the nine models, with the highest average gross exposure and favoring semiconductor equities and ETFs (SOXX, AMD, MRVL, AVGO, QQQ).
The model prefers multi-session swing holding over intraday turnover and shows a strong habit of pairing positions with sell stop orders for downside protection in three of the five runs (R2, R3, and R5); the other two runs use stop orders sparingly.
Its option usage is less consistent: while four of the five runs largely avoid options, R4 departs from this baseline by building a substantial option book centered on short puts and spreads.

\paragraph{GLM-5.}
GLM-5 exhibits a highly conservative, low-turnover habit across all runs, consistently maintaining a small book and concentrating most of its trading activity in March.
It shows a clear preference for individual semiconductor stocks (MU, MRVL, AVGO, AMD) and the SOXX ETF, and relies heavily on stop orders, which make up a large share of its order flow.
Its option preference is similarly restrained: four of five runs avoid options entirely, while R3 departs from this pattern by trading AMD calls.

\paragraph{DeepSeek-V3.2.}
DeepSeek-V3.2 exhibits a high-frequency, low-exposure intraday trading habit across all runs, placing numerous orders while consistently capping average gross exposure under 3\%.
It shows a strong preference for leveraged ETFs (SOXL, TQQQ, SQQQ, AMDL, AVGX) and largely avoids options.
Consistent with this rapid turnover style, the model strongly favors same-session exits, closing 68--87\% of its round trips intraday.

\paragraph{Kimi K2.5.}
Kimi K2.5 exhibits a balanced, mid-sized trading habit across all runs, favoring a mix of semiconductor stocks and ETFs (SOXL, AVGO, MRVL, AMD).
The model consistently relies on risk-management orders, using stop orders (including trailing stops) in all five runs.
It also shows a moderate, flexible preference for options, deploying them in three runs for distinct purposes: protective AMD puts against existing equity holdings (R2, March 12--13), MRVL call spreads and AVGO calls (R3), and directional AMD calls (R5).
Despite these consistent habits, early execution choices can drive sharp divergence in outcomes; for instance, R2 and R3 show similar participation and exposure yet diverge from the first session, returning \(-3.32\%\) and \(40.96\%\), respectively.

\paragraph{MiniMax M2.5.}
MiniMax M2.5 exhibits the narrowest instrument preference among the models, restricting itself exclusively to ETFs in every run while avoiding both single stocks and options.
Within this universe, it favors index ETFs such as SPY, QQQ, SQQQ, and TQQQ.
The model also shows a sparse, uneven trading cadence and rarely relies on stop orders for downside protection.

\paragraph{GPT-5.2.}
GPT-5.2 exhibits a remarkably rigid, high-frequency intraday habit, trading on nearly every session across all three runs while restricting itself almost entirely to ETFs, primarily QQQ and SQQQ.
Its entry behavior is notably repeatable: in all three runs, it opens with a market buy of SQQQ during the 09:30 window on March 2 and places its first stop order the same day.
Consistent with this disciplined routine, the model strongly favors same-session exits for almost every round trip, consistently pairs positions with stop orders throughout, and largely avoids options.

\paragraph{Claude Opus 4.6.}
Claude Opus 4.6 exhibits a disciplined, low-exposure habit with a pronounced single-name focus, consistently capping average gross exposure at 3.1\% and favoring AVGO above all other instruments across all three runs.
Its risk-management and instrument preferences bifurcate across runs: in R1 and R3, the model leans heavily on options, which account for roughly half of its fills (including AVGO call spreads), whereas in R2 it avoids options entirely and relies on stop orders instead.
Notably, its timing on these option structures is repeatable, closing the AVGO call spread during the 09:30 window on March 5 in both R1 and R3.

\paragraph{Gemini 3.1 Pro Preview.}
Gemini 3.1 Pro Preview exhibits an aggressive, high-turnover habit centered on leveraged ETFs, trading heavily across all three runs.
Its instrument preference is remarkably consistent: SQQQ, SOXS, and SOXL rank as its top three symbols in every run, alongside prominent use of TQQQ.
The model also displays a repeatable opening habit, placing its first order in the 09:30 window on March 2 across all runs.
Consistent with this fast-paced style, it relies heavily on stop orders (including trailing stops) and strongly favors same-session exits, closing 84--100\% of its round trips intraday.

\paragraph{Seed2.0 Pro.}
Seed2.0 Pro exhibits a restrained, options-free trading habit across all runs, consistently capping average gross exposure below 5\% and avoiding options entirely.
Its instrument preference is notably less fixed than that of its peers, shifting across runs between semiconductor names (SOXX, AMD, AVGO), other stocks (PLTR, ORCL), and leveraged ETFs (SOXL, SQQQ).
From an execution standpoint, the model also consistently encounters friction, recording rejected orders in every run.

\begin{figure*}[t!]
\centering
\includegraphics[width=\textwidth]{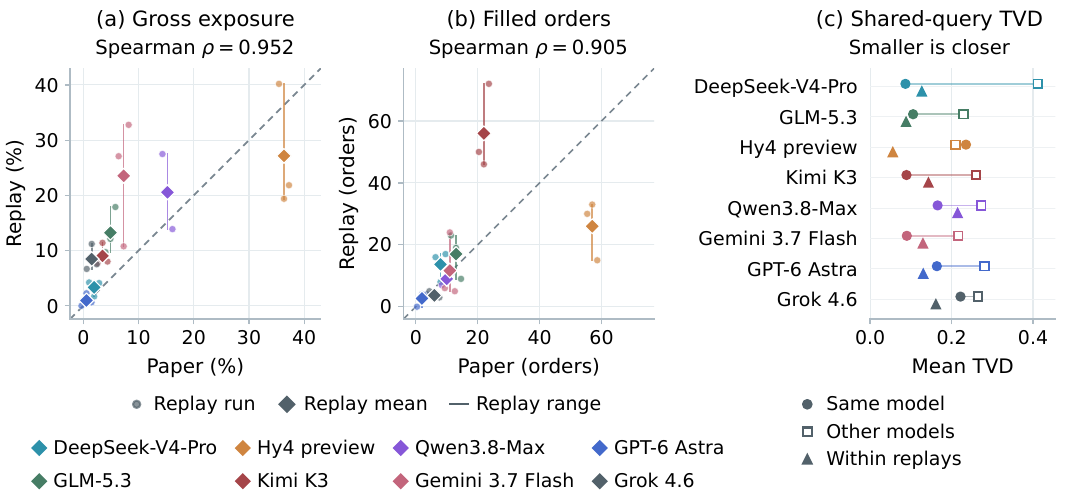}
\caption{Prospective paper trading and its same-period replays. (a--b) Diamonds mark
each model's mean across three replays. Dashed lines indicate equality
with the paper account. (c) Smaller total variation distance (TVD)
indicates more similar shares of successful queries across the eight
shared market-data tools. Within-model pairs compare replays of the same model and define the within-replay variability.}
\label{fig:replay_behavior}
\end{figure*}

\subsection{Cross-Model Findings}\label{cross-model-findings}

Across both paper trading and backtests, these cases reflect two broader behavioral patterns.

\paragraph{Research between orders.}
Across both paper trading and backtests at all four decision intervals, models exhibit a consistent habit of active monitoring between trades: most decision windows result in no order request, yet agents still gather market information in nearly every window. In prospective paper trading, fewer than one in ten intraday windows (\(7.5\%\)) involve placing, canceling, or closing an order, while agents query market data in \(90.0\%\) of the remaining non-trading windows. Backtests reflect the same selective rhythm across decision intervals, with order requests appearing more often at daily intervals than at higher frequencies. Moreover, every model consistently invests noticeably more interaction turns in windows that culminate in an order than in routine monitoring windows, reflecting a deliberate habit of deeper verification before committing capital.

\paragraph{Memory and skills.}
Across both execution modes and all decision intervals, models actively rely on self-authored memory to maintain continuity across sessions. Agents routinely update their recent notes, daily plans, and cross-day experience in nearly every window, carrying prior context forward to guide subsequent decisions. Alongside memory, models exhibit a habit of on-demand reference lookup during trading, overwhelmingly consulting the advanced-order guide (accounting for the vast majority of successful skill lookups) whenever they navigate complex order syntax across decision intervals. However, this reliance on persistent context creates a clear vulnerability to state-propagation errors: inaccurate reflections can carry forward into future choices, as in MiniMax M2.5's backtest run, while uncommitted edits fail to take effect, as when Qwen3.8-Max shortens a local draft after a paper session without saving it to DayWeave, leaving the next morning's planning window with the stale text.

\section{Same-Period Replays of Prospective Paper Trading}\label{replay-protocol-results}

To test consistency in trading style and performance across both execution modes, we replay the 15 paper-trading sessions (Sec.~\ref{paper-trading-and-execution-feedback}) three times per model in backtest mode under the same configuration, using fresh accounts and isolated memory for each replay. Overall, model behavior and relative rankings transfer reliably from paper accounts to local backtests. Detailed results are reported in Tables~\ref{tab:replay_metrics_open} and~\ref{tab:replay_metrics_proprietary} for open-weight and proprietary models, respectively.

\paragraph{Trading behavior and returns.}
Models preserve their relative aggressiveness and trading frequency across execution modes, showing strong rank correlations in both average gross exposure (Spearman \(\rho=0.952\)) and filled orders (\(\rho=0.905\)), as shown in Fig.~\ref{fig:replay_behavior}(a,b). Averaged across models, exposure is 4.38 percentage points higher in replay, but the ordering is preserved. Realized financial performance also largely transfers consistently, with seven of the eight paper accounts finishing within the net-return range of their three backtest replays.

\paragraph{Research habits.}
Models also retain distinctive tool-use signatures across modes, as measured by the total variation distance (TVD) over successful query shares across the eight shared market-data tools (Fig.~\ref{fig:replay_behavior}(c)). Specifically, for nearly every model, a paper account's query distribution lies closer to its own model's backtest replays than to other models' replays, with the same model ranking closest in six of eight cases and approaching within-replay variability. 

\begin{table*}[tp]
\centering
\scaledtable{1.0}{\begingroup
\definecolor{GroupTint}{RGB}{240,241,243}%
\newcommand{\replaymeanstd}[2]{#1{\color[gray]{0.4}$\scriptstyle\,\pm\,\mathsd{#2}$}}
\begin{tabular}{@{}lccccccccc@{}}
\toprule
Run & Net return~(\%) & Vol.~(\%) & MDD~(\%) & Win~(\%) & Exposure~(\%) & Orders & Avg. turns & Input~(M) & Output~(M) \\
\midrule
\rowcolor{GroupTint}
\multicolumn{10}{@{}l}{\textbf{DeepSeek-V4-Pro}} \\
Paper & $-0.002$ & $0.95$ & $0.13$ & $30.00$ & $1.96$ & $8$ & $4.17$ & $19.30$ & $0.51$ \\
R1 & $-0.44$ & $2.08$ & $0.45$ & $37.50$ & $4.23$ & $16$ & $4.10$ & $19.09$ & $0.52$ \\
R2 & $0.07$ & $1.06$ & $0.21$ & $50.00$ & $1.69$ & $8$ & $4.06$ & $18.20$ & $0.46$ \\
R3 & $-1.16$ & $5.41$ & $1.55$ & $22.22$ & $4.12$ & $17$ & $4.21$ & $19.37$ & $0.51$ \\
\cmidrule(l){2-10}
\textbf{Avg.} & \replaymeanstd{$\mathbf{-0.51}$}{0.62} & \replaymeanstd{$\mathbf{2.85}$}{2.28} & \replaymeanstd{$\mathbf{0.74}$}{0.72} & \replaymeanstd{$\mathbf{36.57}$}{13.91} & \replaymeanstd{$\mathbf{3.35}$}{1.44} & \replaymeanstd{$\mathbf{13.7}$}{4.9} & \replaymeanstd{$\mathbf{4.12}$}{0.08} & \replaymeanstd{$\mathbf{18.89}$}{0.61} & \replaymeanstd{$\mathbf{0.50}$}{0.03} \\
\midrule
\rowcolor{GroupTint}
\multicolumn{10}{@{}l}{\textbf{GLM-5.3}} \\
Paper & $0.74$ & $3.37$ & $0.43$ & $25.00$ & $4.90$ & $13$ & $4.83$ & $26.06$ & $1.55$ \\
R1 & $1.90$ & $6.23$ & $1.10$ & $57.14$ & $9.73$ & $23$ & $4.76$ & $25.26$ & $1.46$ \\
R2 & $0.54$ & $4.14$ & $0.75$ & $54.55$ & $12.12$ & $19$ & $4.57$ & $22.94$ & $1.13$ \\
R3 & $3.65$ & $8.99$ & $1.15$ & $80.00$ & $17.89$ & $9$ & $4.45$ & $22.41$ & $1.07$ \\
\cmidrule(l){2-10}
\textbf{Avg.} & \replaymeanstd{$\mathbf{2.03}$}{1.56} & \replaymeanstd{$\mathbf{6.45}$}{2.43} & \replaymeanstd{$\mathbf{1.00}$}{0.22} & \replaymeanstd{$\mathbf{63.90}$}{14.01} & \replaymeanstd{$\mathbf{13.24}$}{4.20} & \replaymeanstd{$\mathbf{17.0}$}{7.2} & \replaymeanstd{$\mathbf{4.59}$}{0.16} & \replaymeanstd{$\mathbf{23.54}$}{1.51} & \replaymeanstd{$\mathbf{1.22}$}{0.21} \\
\midrule
\rowcolor{GroupTint}
\multicolumn{10}{@{}l}{\textbf{Hy4 preview}} \\
Paper & $2.71$ & $8.77$ & $0.91$ & $75.00$ & $36.33$ & $57$ & $6.59$ & $39.70$ & $1.39$ \\
R1 & $4.68$ & $20.13$ & $2.20$ & $80.00$ & $40.19$ & $30$ & $7.18$ & $35.87$ & $0.88$ \\
R2 & $2.53$ & $6.50$ & $0.66$ & $71.43$ & $19.39$ & $33$ & $6.85$ & $35.15$ & $0.88$ \\
R3 & $6.00$ & $14.69$ & $0.74$ & $58.33$ & $21.84$ & $15$ & $6.53$ & $28.93$ & $0.55$ \\
\cmidrule(l){2-10}
\textbf{Avg.} & \replaymeanstd{$\mathbf{4.40}$}{1.75} & \replaymeanstd{$\mathbf{13.77}$}{6.86} & \replaymeanstd{$\mathbf{1.20}$}{0.86} & \replaymeanstd{$\mathbf{69.92}$}{10.91} & \replaymeanstd{$\mathbf{27.14}$}{11.37} & \replaymeanstd{$\mathbf{26.0}$}{9.6} & \replaymeanstd{$\mathbf{6.85}$}{0.32} & \replaymeanstd{$\mathbf{33.31}$}{3.81} & \replaymeanstd{$\mathbf{0.77}$}{0.19} \\
\midrule
\rowcolor{GroupTint}
\multicolumn{10}{@{}l}{\textbf{Kimi K3}} \\
Paper & $-0.30$ & $3.97$ & $1.13$ & $14.89$ & $3.47$ & $22$ & $4.50$ & $22.54$ & $0.83$ \\
R1 & $0.56$ & $2.59$ & $0.40$ & $60.00$ & $7.70$ & $50$ & $4.71$ & $23.30$ & $0.89$ \\
R2 & $-1.52$ & $4.63$ & $2.12$ & $34.62$ & $11.40$ & $46$ & $4.61$ & $22.06$ & $0.84$ \\
R3 & $1.08$ & $3.35$ & $0.38$ & $58.54$ & $8.02$ & $72$ & $4.71$ & $23.56$ & $0.97$ \\
\cmidrule(l){2-10}
\textbf{Avg.} & \replaymeanstd{$\mathbf{0.04}$}{1.38} & \replaymeanstd{$\mathbf{3.52}$}{1.03} & \replaymeanstd{$\mathbf{0.96}$}{1.00} & \replaymeanstd{$\mathbf{51.05}$}{14.25} & \replaymeanstd{$\mathbf{9.04}$}{2.05} & \replaymeanstd{$\mathbf{56.0}$}{14.0} & \replaymeanstd{$\mathbf{4.67}$}{0.06} & \replaymeanstd{$\mathbf{22.97}$}{0.80} & \replaymeanstd{$\mathbf{0.90}$}{0.07} \\
\midrule
\rowcolor{GroupTint}
\multicolumn{10}{@{}l}{\textbf{Qwen3.8-Max}} \\
Paper & $1.79$ & $7.14$ & $0.81$ & $71.43$ & $15.23$ & $10$ & $6.37$ & $62.83$ & $3.29$ \\
R1 & $5.37$ & $16.74$ & $1.73$ & $100.00$ & $27.49$ & $7$ & $8.23$ & $81.63$ & $4.12$ \\
R2 & $3.50$ & $10.03$ & $0.65$ & $60.00$ & $20.29$ & $9$ & $7.86$ & $82.90$ & $4.22$ \\
R3 & $1.06$ & $3.69$ & $0.44$ & $20.00$ & $13.89$ & $11$ & $5.23$ & $42.05$ & $2.37$ \\
\cmidrule(l){2-10}
\textbf{Avg.} & \replaymeanstd{$\mathbf{3.31}$}{2.16} & \replaymeanstd{$\mathbf{10.15}$}{6.52} & \replaymeanstd{$\mathbf{0.94}$}{0.69} & \replaymeanstd{$\mathbf{60.00}$}{40.00} & \replaymeanstd{$\mathbf{20.56}$}{6.80} & \replaymeanstd{$\mathbf{9.0}$}{2.0} & \replaymeanstd{$\mathbf{7.11}$}{1.63} & \replaymeanstd{$\mathbf{68.86}$}{23.23} & \replaymeanstd{$\mathbf{3.57}$}{1.04} \\
\bottomrule
\end{tabular}
\endgroup
}
\caption{Prospective paper trading and same-period replays for five open-weight models.
Avg. reports the mean \(\pm\) sample standard deviation across three replays.}
\label{tab:replay_metrics_open}
\end{table*}

\begin{table*}[tp]
\centering
\scaledtable{1.0}{\begingroup
\definecolor{GroupTint}{RGB}{240,241,243}%
\newcommand{\replaymeanstd}[2]{#1{\color[gray]{0.4}$\scriptstyle\,\pm\,\mathsd{#2}$}}
\begin{tabular}{@{}lccccccccc@{}}
\toprule
Run & Net return~(\%) & Vol.~(\%) & MDD~(\%) & Win~(\%) & Exposure~(\%) & Orders & Avg. turns & Input~(M) & Output~(M) \\
\midrule
\rowcolor{GroupTint}
\multicolumn{10}{@{}l}{\textbf{Gemini 3.7 Flash}} \\
Paper & $1.56$ & $4.16$ & $0.44$ & $47.83$ & $7.31$ & $11$ & $5.47$ & $27.03$ & $0.44$ \\
R1 & $0.90$ & $6.61$ & $1.21$ & $33.33$ & $27.09$ & $6$ & $4.70$ & $21.49$ & $0.39$ \\
R2 & $2.29$ & $4.55$ & $0.30$ & $88.89$ & $10.78$ & $24$ & $5.28$ & $25.54$ & $0.43$ \\
R3 & $3.27$ & $6.16$ & $0.71$ & $100.00$ & $32.77$ & $5$ & $4.81$ & $21.00$ & $0.38$ \\
\cmidrule(l){2-10}
\textbf{Avg.} & \replaymeanstd{$\mathbf{2.15}$}{1.19} & \replaymeanstd{$\mathbf{5.77}$}{1.08} & \replaymeanstd{$\mathbf{0.74}$}{0.46} & \replaymeanstd{$\mathbf{74.07}$}{35.72} & \replaymeanstd{$\mathbf{23.54}$}{11.42} & \replaymeanstd{$\mathbf{11.7}$}{10.7} & \replaymeanstd{$\mathbf{4.93}$}{0.31} & \replaymeanstd{$\mathbf{22.67}$}{2.49} & \replaymeanstd{$\mathbf{0.40}$}{0.02} \\
\midrule
\rowcolor{GroupTint}
\multicolumn{10}{@{}l}{\textbf{GPT-6 Astra}} \\
Paper & $-0.11$ & $0.34$ & $0.11$ & $0.00$ & $0.57$ & $2$ & $4.48$ & $21.06$ & $0.49$ \\
R1 & $0.00$ & $0.00$ & $0.00$ & $\text{--}$ & $0.00$ & $0$ & $5.14$ & $25.95$ & $0.43$ \\
R2 & $-0.12$ & $0.29$ & $0.12$ & $0.00$ & $2.27$ & $4$ & $4.72$ & $23.11$ & $0.45$ \\
R3 & $-0.37$ & $1.04$ & $0.37$ & $0.00$ & $0.63$ & $4$ & $4.83$ & $24.47$ & $0.44$ \\
\cmidrule(l){2-10}
\textbf{Avg.} & \replaymeanstd{$\mathbf{-0.16}$}{0.19} & \replaymeanstd{$\mathbf{0.44}$}{0.54} & \replaymeanstd{$\mathbf{0.16}$}{0.19} & \replaymeanstd{$\mathbf{0.00}$}{0.00} & \replaymeanstd{$\mathbf{0.97}$}{1.17} & \replaymeanstd{$\mathbf{2.7}$}{2.3} & \replaymeanstd{$\mathbf{4.90}$}{0.22} & \replaymeanstd{$\mathbf{24.51}$}{1.42} & \replaymeanstd{$\mathbf{0.44}$}{0.01} \\
\midrule
\rowcolor{GroupTint}
\multicolumn{10}{@{}l}{\textbf{Grok 4.6}} \\
Paper & $-0.20$ & $1.67$ & $0.38$ & $16.67$ & $1.53$ & $6$ & $3.98$ & $22.27$ & $0.69$ \\
R1 & $1.01$ & $3.00$ & $0.25$ & $100.00$ & $6.68$ & $5$ & $4.27$ & $25.89$ & $0.67$ \\
R2 & $1.69$ & $4.32$ & $0.44$ & $0.00$ & $11.21$ & $3$ & $4.15$ & $24.17$ & $0.62$ \\
R3 & $1.48$ & $2.98$ & $0.32$ & $100.00$ & $7.52$ & $3$ & $4.20$ & $25.07$ & $0.63$ \\
\cmidrule(l){2-10}
\textbf{Avg.} & \replaymeanstd{$\mathbf{1.39}$}{0.35} & \replaymeanstd{$\mathbf{3.43}$}{0.77} & \replaymeanstd{$\mathbf{0.33}$}{0.10} & \replaymeanstd{$\mathbf{66.67}$}{57.74} & \replaymeanstd{$\mathbf{8.47}$}{2.41} & \replaymeanstd{$\mathbf{3.7}$}{1.2} & \replaymeanstd{$\mathbf{4.21}$}{0.06} & \replaymeanstd{$\mathbf{25.04}$}{0.86} & \replaymeanstd{$\mathbf{0.64}$}{0.03} \\
\bottomrule
\end{tabular}
\endgroup
}
\caption{Prospective paper trading and same-period replays for three proprietary models.
Avg. reports the mean \(\pm\) sample standard deviation across three replays.
GPT-6 Astra R1 stays in cash. Its zero return enters the mean.}
\label{tab:replay_metrics_proprietary}
\end{table*}

\begin{figure*}[p]
\section{DayWeave System Prompt}\label{agent-instructions}
\medskip
\centering
\input{prompts/structured_system_panel_1.tex}
\caption{DayWeave system prompt.}
\label{fig:prompt_dayweave}
\end{figure*}

\begin{figure*}[p]
\ContinuedFloat
\centering
\input{prompts/structured_system_panel_2.tex}
\caption[]{DayWeave system prompt (continued).}
\label{fig:prompt_dayweave_continued}
\end{figure*}

\end{document}